\pdfoutput=1

\documentclass[10pt,twocolumn,letterpaper]{article}

\usepackage[pagenumbers]{cvpr}      %

\usepackage{cuted}             %
\usepackage{caption}           %
\usepackage{bm}
\usepackage{multirow}
\usepackage{colortbl}
\usepackage{etoolbox}
\usepackage{chapterbib}        %

\makeatletter
\def\SuppAuxInput{\@input}
\patchcmd{\@include}{\string\@input{#1.aux}}{\string\SuppAuxInput{#1.aux}}{}{}
\makeatother

\DeclareMathOperator*{\softmax}{softmax}
\DeclareMathOperator*{\argmin}{arg\,min}
\newcommand{\reimpl}{}   %
\xspaceaddexceptions{\reimpl}                   %

\definecolor{cvprblue}{rgb}{0.21,0.49,0.74}
\usepackage[pagebackref,breaklinks,colorlinks,allcolors=cvprblue]{hyperref}

\title{VersoGS: Editing the Hidden Side of a 3D Gaussian Scene from a Single Image}

\author{%
Boyu Wei$^{*}$\qquad
Chuanzhi Xu$^{*\dagger}$\qquad
Xuanhua Yin\qquad
Yiyang Li\\[4pt]
School of Computer Science, The University of Sydney, Sydney, Australia\\[2pt]
{\tt\small chuanzhi.xu@sydney.edu.au}\qquad\href{https://github.com/nortable/VersoGS}{\tt\small github.com/nortable/VersoGS}
}
\hypersetup{pdftitle={VersoGS: Editing the Hidden Side of a 3D Gaussian Scene from a Single Image},pdfauthor={Boyu Wei, Chuanzhi Xu, Xuanhua Yin, Yiyang Li}}

\AtEndPreamble{\crefname{appendix}{Appendix}{Appendices}\Crefname{appendix}{Appendix}{Appendices}}

\begin{document}
\maketitle
{\let\thefootnote\relax\footnotetext{$^{*}$Equal contribution.\quad $^{\dagger}$Corresponding author.}}

\begin{strip}
\centering
\includegraphics[width=\textwidth]{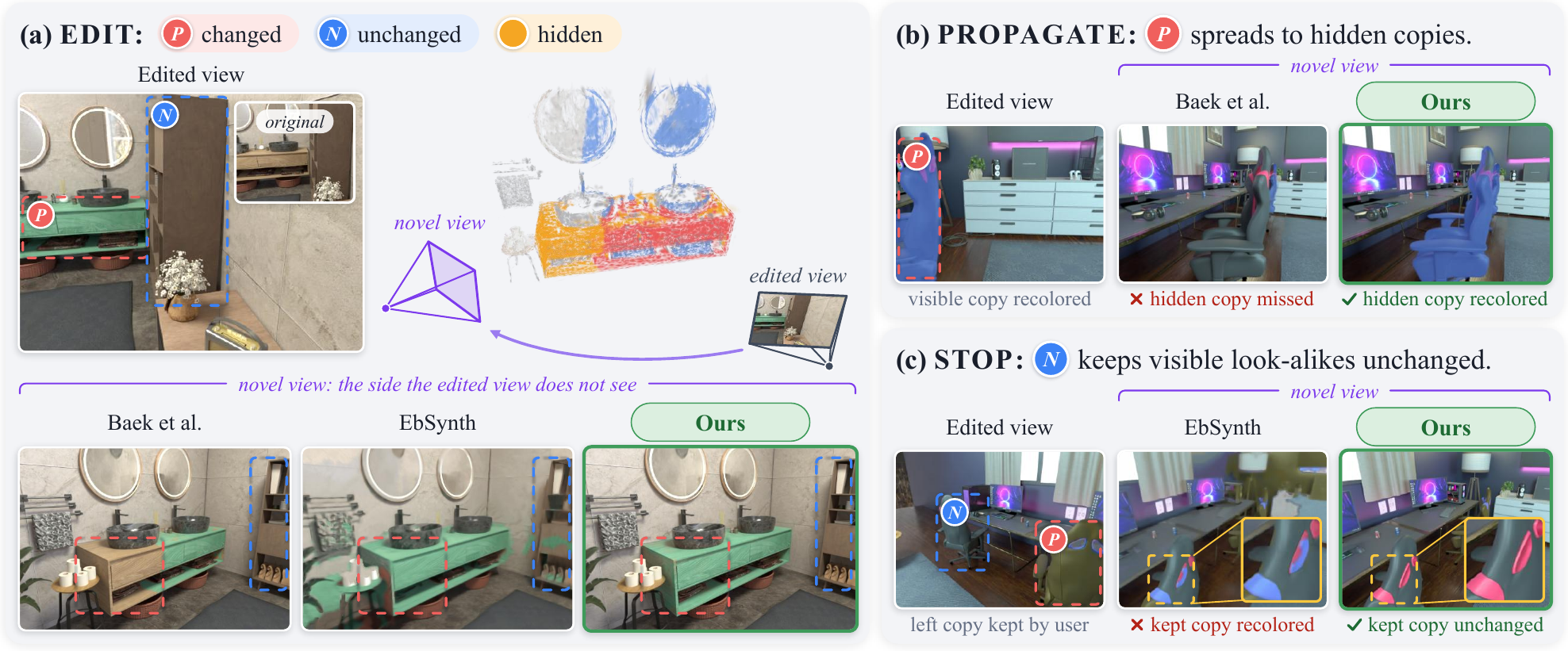}
\captionsetup{hypcap=false}
\captionof{figure}{Each panel shows the edited view and novel-view results of VersoGS (Ours) and of the prior methods Baek~\etal~\cite{baek2026texture} and EbSynth~\cite{jamriska2019stylizing}.
In (a), the red box marks the hidden part of the edited vanity, and the blue box marks a cabinet that the user kept unchanged.}
\label{fig:teaser}
\captionsetup{hypcap=true}
\vspace{-4pt}%
\end{strip}

\begin{abstract}
3D Gaussian Splatting (3DGS) scenes render in real time and are now edited as assets, most directly by editing one rendered view in a 2D image editor.
However, one edited view shows only part of the edit.
The view hides the far side of the object and does not show whether identical objects elsewhere in the scene should change.
Most existing single-image editors fit the scene to views derived from the edit and do not reach hidden surfaces, whereas methods that spread the edit by appearance reach hidden surfaces but also recolor the background.
Even so, the view also marks where the edit stops, because every pixel that the user saw and kept unchanged shows a surface that the edit does not reach.
We present VersoGS, a feed-forward model that compares every Gaussian with the Gaussians under changed and unchanged pixels and predicts its new color in three stages.
The edit scope selects the Gaussians of the edited object, including its hidden side.
The color transfer carries a local color map from the changed pixels to these Gaussians.
An optional instance propagation extends the edit to hidden copies only when no visible copy keeps its color.
Once a scene is encoded, an edit from any view takes about two seconds, without optimization or rendering.
On VersoBench, a new benchmark with ground truth for hidden surfaces, VersoGS raises the peak signal-to-noise ratio inside the edited region by 3.7\,dB over the best of ten baselines that take a single edited view.
On repeated objects, the instance propagation lowers the color error on hidden copies by a third and changes only 2\% of the background.
\end{abstract}

\section{Introduction}
\label{sec:intro}

3D Gaussian Splatting (3DGS)~\cite{kerbl3Dgaussians} reconstructs a scene as a set of Gaussians that renders in real time, and such scenes are increasingly edited as assets.
For appearance, the most direct interface is an image.
A user recolors an object in one rendered view with any 2D tool and expects the whole scene to follow (\cref{fig:teaser}).
This interface keeps the precision of mature image editors, and recent methods adopt it.
They propagate the edit to other views by matching and fine-tune the scene~\cite{baek2026texture,jaganathan2024iceg}, fit the scene to the edited view directly~\cite{luo2024single,lieber2026instant} or as a style reference~\cite{mei2024regs}, or generate edited views with video and multi-view diffusion models~\cite{chen2026vip3de,chen2026omni3dedit}.

These methods share one mechanism.
They turn the edit into target images and optimize the scene until its renderings match, which gives precise edits on the surfaces that the target images show.
However, the edit then reaches a Gaussian only if some target image shows that Gaussian in its new color.
Surfaces that the edited view does not see have no counterpart in it, so matching does not edit them, and generated views drift away from the actual asset.
Methods that relate the edit to appearance behave the other way.
Edit propagation in images and videos~\cite{an2008appprop,jamriska2019stylizing} and recoloring through color networks or palettes~\cite{mazzucchelli2026virgi,gong2023recolornerf,chao2026reparamgs} spread the edit to surfaces of similar color.
These methods reach hidden surfaces, but for an edit of one object they also recolor the background.
As a result, existing methods either miss the hidden side of the edit or change the rest of the scene along with it (\cref{fig:teaser}a).

The underlying difficulty is that one view does not fully determine the edit.
The view shows how the surfaces it sees have changed.
It shows neither the back of a recolored chair nor the identical chairs elsewhere in the room, and the same view can come from an edit of this chair or from an edit of every chair of its kind.
A segmentation of the scene~\cite{ye2024gaussiangrouping,cen2025saga} might seem to answer these questions.
However, a segmentation labels each Gaussian once per scene, whereas the extent of an edit changes from one edit to the next.
Therefore, an editor has to decide for every Gaussian, including those that the edited view does not show, whether the edit concerns it and what its new color should be.

Despite this ambiguity, the edited view holds more evidence than the change itself.
Every pixel that the user saw and kept unchanged shows a surface that the edit does not reach.
The changed and the unchanged pixels form two sets of examples, and the extent of the edit then becomes a comparison in which a Gaussian follows the edit when it resembles the changed surfaces more than the unchanged ones.
The same comparison can decide where the edit ends on the visible surface, how far it extends behind that surface, and whether a hidden copy of the edited object follows.

In this paper, we present VersoGS, whose name comes from verso, the back of a page.
VersoGS is a feed-forward model that completes a single-image edit inside a 3DGS scene (\cref{fig:pipeline}).
It takes the Gaussians under changed pixels as positive seeds and those under unchanged pixels as negative seeds, and it makes the comparison above in three stages.
The edit scope selects the Gaussians that the edit concerns, including those on the hidden side of the edited object, and the color transfer gives the edit to a hidden Gaussian only when the Gaussian resembles the positive seeds more than the negative ones (\cref{fig:teaser}a).
The optional instance propagation extends the edit to other copies only when the view shows no copy that the user kept unchanged (\cref{fig:teaser}b,c).
Once the scene is encoded, VersoGS returns a standard 3DGS file in about two seconds per edit.

Measuring such edits requires ground truth on the surfaces that the edited view does not see.
Therefore, we build VersoBench, in which every edit of an indoor Blender scene is rendered from many views, for single objects and for objects with several copies.
On single objects, VersoGS matches the ground truth in novel views more closely than ten baselines that take a single edited view.
On repeated objects, it reaches the error of the best baselines on hidden copies with a small fraction of their changed background, and it extends none of the edits in which the user kept a visible copy unchanged.

Our contributions can be summarized as follows.
\begin{itemize}
\item We show that the unchanged part of an edited view is evidence of where the edit stops. It settles what the changed pixels leave open, namely how far the edit extends over similar surfaces and whether hidden copies follow.
\item We present VersoGS, which turns this evidence into a comparison of every Gaussian with the seeds under changed and unchanged pixels, and completes an edit on hidden surfaces and copies in one forward pass without per-scene optimization.
\item We build VersoBench, with multi-view ground truth for hidden surfaces and repeated objects. On VersoBench, VersoGS outperforms ten baselines, both 2D propagation and 3D fitting methods.
\end{itemize}

\section{Related Work}
\label{sec:related}

\noindent{\textbf{Editing Gaussian Scenes from 2D Guidance.}}
Text-driven editors such as Instruct-NeRF2NeRF~\cite{haque2023instructnerf2nerf}, GaussianEditor~\cite{chen2024gaussianeditor}, DGE~\cite{chen2024dge}, GaussCtrl~\cite{wu2024gaussctrl} and EditSplat~\cite{lee2025editsplat} edit renderings of the scene with an instruction-following diffusion model and fit the scene to them.
Given an edited view, Baek~\etal~\cite{baek2026texture} and ICE-G~\cite{jaganathan2024iceg} propagate it by matching and fine-tune the scene, while Luo~\etal~\cite{luo2024single}, Instant Colorization~\cite{lieber2026instant} and ReGS~\cite{mei2024regs} fit the scene to it directly or as a style reference.
ViP3DE~\cite{chen2026vip3de}, Omni-3DEdit~\cite{chen2026omni3dedit} and JointEdit3D~\cite{zhu2026jointedit3d} generate edited views with video and multi-view diffusion priors.
VF-Editor~\cite{qin2026vfeditor} predicts per-Gaussian changes from text in one pass, while ShapeUP~\cite{gat2026shapeup} and SplatPainter~\cite{zheng2026splatpainter} edit single objects from edited images.
However, the text-driven and image-driven editors optimize or regenerate the scene for every edit, and the optimization reaches only the surfaces that their target views show, whereas the other editors take a text instruction or a single object rather than an edited view of a scene.
In contrast, VersoGS compares every Gaussian of the given scene with the seeds of one edited view instead of matching rendered targets, so it edits a whole scene in one forward pass and also reaches the Gaussians that no target view shows.

\noindent{\textbf{Recoloring and Edit Propagation.}}
VIRGi~\cite{mazzucchelli2026virgi} recolors its own Gaussian representation by tuning its color network and a soft segmentation network on a recolored image, while RecolorNeRF~\cite{gong2023recolornerf} and Chao and Gingold~\cite{chao2026reparamgs} expose a few scene palette colors for editing.
ReTouchGS~\cite{xu2026retouchgs} fits a scene-level color lookup table to one edited view and its original rendering.
In 2D, edit propagation takes the edits at sparse user strokes as constraints and spreads them by appearance~\cite{lischinski2006interactive,an2008appprop,xu2009efficient}.
Learned colorization takes sparse color hints as input~\cite{zhang2017real}, EbSynth~\cite{jamriska2019stylizing} propagates an edited frame through a video, and CHROMA~\cite{shin2026chroma} aligns appearance across views in one pass.
However, these methods decide by appearance which surfaces an edit concerns.
For an edit of one object, they also recolor other surfaces of a similar color, and they can miss a hidden part of the object that has another color.
Instead, VersoGS decides for each Gaussian from what the user changed and what the user kept unchanged, so surfaces that resemble the kept ones stay out of the edit, while the hidden side of the edited object stays in it.

\noindent{\textbf{Feed-Forward 3D Models and Segmentation.}}
Feed-forward networks such as pixelSplat~\cite{charatan2024pixelsplat}, LRM~\cite{hong2024lrm} and VGGT~\cite{wang2025vggt} reconstruct objects and scenes from images in one pass, while SceneSplat~\cite{li2025scenesplat} predicts semantic features directly from the Gaussians of a scene.
Gaussian Grouping~\cite{ye2024gaussiangrouping}, SAGA~\cite{cen2025saga} and LangSplat~\cite{qin2024langsplat} assign Gaussians to objects or concepts by lifting 2D masks or language features into the scene, and SAM~3~\cite{carion2026sam3} finds all image instances that match an exemplar.
However, these models answer from the scene or the prompt alone, whereas the extent of an edit depends on the edit itself, because one edit covers half of an object, another one of two identical objects, and a third every copy.
Therefore, VersoGS keeps their feed-forward setting and semantic features but conditions every decision on the edited view, so the same scene gets a different selection for every edit.

\section{VersoGS}
\label{sec:method}

\begin{figure*}[t]
\centering
\includegraphics[width=\textwidth]{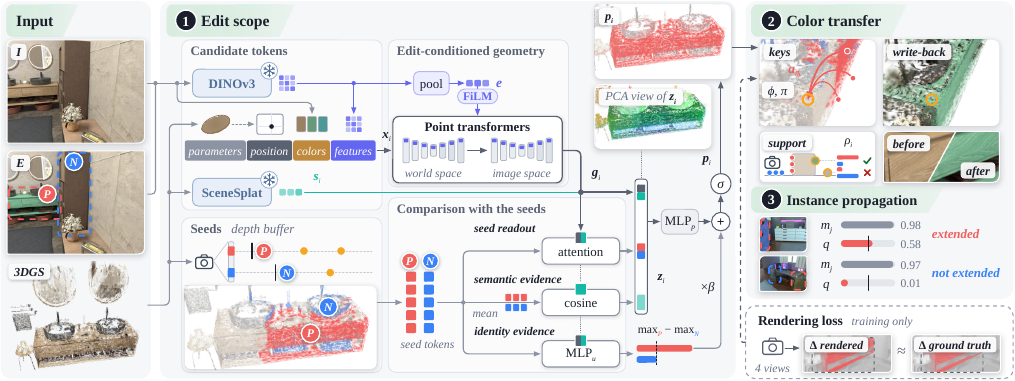}
\caption{Overview of VersoGS.
Red marks the positive seeds and the edit, blue marks the negative seeds and what the user kept unchanged, and orange marks hidden Gaussians.
Snowflakes mark the two frozen encoders, and the three numbered parts follow \cref{sec:scope,sec:transfer,sec:instances}.}
\label{fig:pipeline}
\end{figure*}

VersoGS edits the appearance of a 3DGS scene from one edited view in a single forward pass (\cref{fig:pipeline}).
The input is a scene with its cameras, the original view $I$ rendered from one of these cameras, and the edited view $E$ that the user made from $I$.
The output is the same scene with a new view-independent color for every Gaussian.
The network weights are shared by all scenes, the semantic features and a voxel table are computed once per scene, and all other quantities per edit.
Every stage reads the images only at the projected Gaussian centers, so the scene is rendered only during training (\cref{sec:training}).

\subsection{Candidate Gaussians and Seeds}
\label{sec:inputs}

\noindent{\textbf{Scene and Edit.}}
A scene is a set of Gaussians $\{(\bm{\mu}_i,\bm{\Sigma}_i,\alpha_i,\mathbf{c}_i,\mathbf{h}_i)\}$ with mean $\bm{\mu}_i$, covariance $\bm{\Sigma}_i$, opacity $\alpha_i$, view-independent color $\mathbf{c}_i\in[0,1]^3$ and higher-order spherical-harmonic coefficients $\mathbf{h}_i$~\cite{kerbl3Dgaussians}.
VersoGS changes $\mathbf{c}_i$ and keeps all other parameters, so the edited scene loads into any 3DGS renderer.
The changed region $D$ is the set of pixels where $E$ and $I$ differ by more than a threshold $\tau$.

\noindent{\textbf{Candidate Gaussians.}}
An edit can concern Gaussians that the view does not see, such as the far side of the edited object.
Therefore, the candidates are all Gaussians in front of the camera, at any depth, whose centers project into an enlarged bounding box of $D$.
Each candidate $i$ receives a token $\mathbf{x}_i$ that holds its own parameters, its projected position and depth, and the colors and DINOv3 features~\cite{simeoni2025dinov3} of $I$ and $E$ at its projected center (\cref{sec:supp_inputs}).
A pretrained SceneSplat encoder~\cite{li2025scenesplat} gives a semantic feature $\mathbf{s}_i$ to every Gaussian, once per scene.

\noindent{\textbf{Positive and Negative Seeds.}}
The seeds are the candidates on the surface that the edited view shows.
Without rendering, a candidate counts as visible when its depth lies within 3\% of a depth buffer of the opaque Gaussian centers (\cref{sec:supp_inputs}).
Visible candidates that project into $D$ form the positive seeds $\mathcal{P}$, the Gaussians that the user changed, and visible candidates outside $D$ form the negative seeds $\mathcal{N}$, the Gaussians that the user saw and kept unchanged.

\subsection{Edit Scope}
\label{sec:scope}

The positive seeds cover the visible part of the edited object, and the edit scope extends this selection to the hidden part and stops it at the boundary of the edit.
Semantic features alone cannot draw this boundary, because a semantic segmentation selects every chair when one chair was recolored, and an instance segmentation selects the whole chair when only its seat was.
Therefore, the edit scope reads the edit and the geometry together.

\noindent{\textbf{Edit-Conditioned Geometry.}}
A global edit vector $\mathbf{e}$, which a small transformer pools from the DINOv3 features of $I$, of $E$ and of their difference, summarizes what changed in the image.
Two point transformers~\cite{wu2024ptv3} then compute the geometric feature $\mathbf{g}_i$ of every candidate, the first in world coordinates and the second in the image coordinates and log depth of the camera, and feature-wise linear modulation (FiLM)~\cite{perez2018film} by $\mathbf{e}$ lets the same geometry give different features for each edit.

\noindent{\textbf{Comparison with the Seeds.}}
A seed readout lets every candidate attend separately to the positive and to the negative seeds.
The semantic evidence computes the same comparison in closed form, from the cosine similarities of $\mathbf{s}_i$ to the mean features of $\mathcal{P}$ and of $\mathcal{N}$, and from the discriminant evidence, the projection of $\mathbf{s}_i$ on the linear discriminant that separates $\mathcal{P}$ from $\mathcal{N}$.
The geometric feature, the semantic feature, the seed readout and the semantic evidence form the candidate embedding $\mathbf{z}_i$, from which a scope head $\mathrm{MLP}_p$ predicts a logit (\cref{sec:supp_scope}).

\noindent{\textbf{Identity Evidence and Scope.}}
Semantic features tell a chair from a table, but they do not show where one chair ends and the next begins, and many false selections fall where two objects touch.
Therefore, an identity head maps every candidate to a unit-length embedding $\mathbf{u}_i=\mathrm{MLP}_u([\mathbf{g}_i,\mathbf{s}_i])$, trained so that the Gaussians of one object instance lie close together.
The best match of a candidate among the positive seeds and among the negative seeds enters the scope with a learned gain $\beta$:
\begin{equation}
p_i=\sigma\Big(\mathrm{MLP}_p(\mathbf{z}_i)+\beta\big(\max_{k\in\mathcal{P}}\mathbf{u}_i^\top\mathbf{u}_k-\max_{n\in\mathcal{N}}\mathbf{u}_i^\top\mathbf{u}_n\big)\Big),
\label{eq:scope}
\end{equation}
where $\sigma$ is the sigmoid function and $p_i$ is the scope probability.
A candidate that matches an object that the user kept unchanged is pushed out of the scope even when its semantics match the edited object.
The scope is the binary selection $p_i>\tfrac12$.

\subsection{Color Transfer}
\label{sec:transfer}

The color transfer gives a new color to each selected Gaussian.
Most of these Gaussians are hidden in the edited view and have no observed color, and a visible one does not own the color of its pixel either, because a pixel blends several Gaussians of different colors.
Therefore, the color transfer reads the edit as a color map that may vary over the object, estimates this map from the pixels of $I$ and $E$, and applies it to each Gaussian's own color.

\noindent{\textbf{Keys and Kernel.}}
The observations of the edit are the keys $\mathcal{K}=\{k\in\mathcal{P}:p_k>\tfrac12\}$, the positive seeds inside the scope.
Each key carries the color $I_k$ of its pixel before the edit, the color $E_k$ after the edit, and a weight $w_k$ that grows with the change between the two (\cref{sec:supp_transfer}).
A Gaussian should read the edit from the keys on the same part of the object, and a kernel over a learned embedding selects them:
\begin{equation}
a_{ik}=\softmax_{k\in\mathcal{K}}\big(-d_{ik}+\log w_k\big),\quad d_{ik}=\|\bm{\phi}_i-\bm{\phi}_k\|^2,
\label{eq:key}
\end{equation}
where the kernel embedding $\bm{\phi}_i=\mathbf{W}[\mathbf{c}_i,\tilde{\bm{\mu}}_i,\mathbf{s}^{16}_i]$ is a linear map of the color $\mathbf{c}_i$ of the Gaussian, its position $\tilde{\bm{\mu}}_i$ normalized by the extent of the selected Gaussians, and the first 16 principal components $\mathbf{s}^{16}_i$ of its semantic feature.
As a result, the back of a recolored part reads from the front of the same part, while the keys of another part or another object receive little weight.

\noindent{\textbf{Local Color Map.}}
For every selected Gaussian, an affine color map is fitted in closed form to the pixel pairs of the keys, weighted by the kernel:
\begin{equation}
\begin{aligned}
(\mathbf{A}_i,\mathbf{b}_i)=\argmin_{\mathbf{A},\,\mathbf{b}}\ &\sum_{k\in\mathcal{K}}a_{ik}\,\big\|\mathbf{A}I_k+\mathbf{b}-E_k\big\|^2\\
&+\lambda\,\big\|[\mathbf{A}\ \mathbf{b}]-[\mathbf{A}_0\ \mathbf{b}_0]\big\|_F^2,
\end{aligned}
\label{eq:map}
\end{equation}
where $(\mathbf{A}_0,\mathbf{b}_0)$ is the same fit over all keys and $\lambda$ keeps the local fit well posed when the keys near a Gaussian show few distinct colors.
A hidden Gaussian takes the mapped color.
A visible Gaussian takes the edited color $E_i$ of the pixel it projects to, and the map adds only the deviation of the Gaussian from the color $I_i$ of that pixel:
\begin{equation}
\hat{\mathbf{c}}_i=
\begin{cases}
E_i+\mathbf{A}_i(\mathbf{c}_i-I_i) & \text{if $i$ is visible,}\\
\mathbf{A}_i\mathbf{c}_i+\mathbf{b}_i & \text{otherwise.}
\end{cases}
\label{eq:newcolor}
\end{equation}
A tint, a hue rotation and a constant offset are affine in color, so the map reproduces them exactly, and the kernel lets the map change from one part of the object to the next.

\noindent{\textbf{Support.}}
Because the kernel of \cref{eq:key} is normalized over the keys, it decides from which keys a Gaussian reads the map, but not whether the edit should reach the Gaussian at all.
As a result, a hidden Gaussian on a surface that the edited object occludes, such as the floor under a chair, would copy the edit from the nearest keys.
The view still holds evidence about such a surface, because the surface usually continues around the object, where the user saw it and kept it unchanged.
Therefore, the support compares the mean kernel values of the keys and of the negative seeds:
\begin{equation}
\rho_i=\log\frac{1}{|\mathcal{K}|}\sum_{k\in\mathcal{K}}w_k\,e^{-d_{ik}}
-\log\frac{1}{|\mathcal{N}|}\sum_{n\in\mathcal{N}}e^{-d_{in}},
\label{eq:support}
\end{equation}
where $d_{in}$ is the squared distance of \cref{eq:key} to a negative seed.
A hidden Gaussian keeps the edit only if $\rho_i\ge0$, that is, if the kernel places it closer to the surfaces that the user changed than to those that the user kept unchanged.
The support adds no learned parameter or tuned threshold.

\noindent{\textbf{Gate and Write-Back.}}
A surface next to the edited object can still resemble the object and pass the support.
There, a per-Gaussian gate $\pi_i=\min\big(1,2\sigma(\mathrm{MLP}_\pi([\mathbf{z}_i,\mathbf{t}]))\big)$ can weaken the change, where $\mathbf{t}$ holds the mean and standard deviation of the changes $E_k-I_k$ over the keys, so the gate depends on both the edit and the Gaussian (\cref{sec:supp_transfer}).
The final write-back uses the scope as a binary selection:
\begin{equation}
\mathbf{c}_i\leftarrow\mathbf{c}_i+\mathbf{1}\big[p_i>\tfrac12\big]\,\mathbf{1}\big[\text{$i$ visible}\vee\rho_i\ge0\big]\,\pi_i\,(\hat{\mathbf{c}}_i-\mathbf{c}_i).
\label{eq:writeback}
\end{equation}

\subsection{Instance Propagation}
\label{sec:instances}

The first two stages edit the selected object, including its hidden side.
The instance propagation is a switch that the user turns on for edits meant to reach other copies, and with it off, VersoGS returns the output of the first two stages.
Other copies of the object, such as a second chair across the room, are not connected to the edited one, and the unchanged part of the view decides whether they should change.
If the user saw another copy and kept it unchanged, the edit is meant for one object (\cref{fig:teaser}c).
If every copy in view changed, the edit is meant for every copy (\cref{fig:teaser}b).

\noindent{\textbf{Exemplar and Unchanged Set.}}
Because this decision compares objects across the whole scene, the instance propagation works on voxels of 3\,cm, each with the mean semantic feature and the mean color of its Gaussians.
The exemplar $\mathcal{X}$ is the set of voxels of the selected Gaussians whose color agrees with their pixel in $I$, and the unchanged set $\mathcal{U}$ is the set of voxels of the visible Gaussians whose pixel the edit did not change.

\noindent{\textbf{Matching and Intent.}}
Every voxel $j$ is compared with the exemplar and the unchanged set through five similarity terms $\mathbf{y}_j$, which measure semantic and color similarity relative to the range that the exemplar itself spans (\cref{sec:supp_instances}).
A linear head turns these terms into the match $m_j$, the probability that the voxel belongs to a copy of the edited object.
The match alone cannot tell whether the copies should change, so a second head decides once per edit whether the edit repeats:
\begin{equation}
m_j=\sigma\big(\gamma_0+\bm{\gamma}^\top\mathbf{y}_j\big),\quad q=\sigma\big(\kappa\,(r_0-r)+\bm{\omega}^\top\mathbf{d}\big),
\label{eq:intent}
\end{equation}
where the unchanged share $r$ is the fraction of the visible voxels similar to the exemplar that belong to $\mathcal{U}$, and $\mathbf{d}$ holds statistics of other compact regions of the same kind.
A large share $r$ means that the user saw copies and kept them unchanged, which lowers the intent $q$.
The edit is extended only if $q>\tfrac12$, and then to the voxels with $q\,m_j>\tfrac12$.

\noindent{\textbf{Color of the Copies.}}
Position has no meaning across instances, so the copies cannot read their change through the kernel of \cref{eq:key}.
Instead, a color table $F$ is fitted to the selected Gaussians, from their colors before the write-back of \cref{eq:writeback} to their colors after it, and $F(\mathbf{c}_i)-\mathbf{c}_i$ is written into the Gaussians of the extended voxels.
The edited object keeps the change of \cref{eq:writeback}, so an edit that is not extended equals the output of the first two stages.

\subsection{Training and Inference}
\label{sec:training}

VersoGS is trained in three stages, each with the earlier parts and the two pretrained encoders frozen (\cref{sec:supp_train}).
The first two stages learn from synthetic edits, which give an exact target color for every Gaussian, and from edits rendered in Blender, which give ground-truth images from many views.
The first stage trains the edit scope with a weighted binary cross-entropy on the scope probability and a contrastive cross-entropy that groups the identity embeddings of each object instance.
The second stage trains the kernel embedding and the gate with a per-Gaussian loss on synthetic edits and a rendering loss on Blender edits, which penalizes any rendered change outside the edited region and teaches the gate where an edit stops.
In this stage, the kernel averages color changes that an auxiliary head predicts at the keys, and at inference the local color map and the support replace this average with the same weights.
The third stage trains the thirteen scalars of \cref{eq:intent} with binary cross-entropies on edits that recolor every copy of an object, one of several copies, or a unique object.
At inference, VersoGS runs the network once per edit and computes the color transfer and the instance propagation in closed form, so no step renders the scene (\cref{sec:supp_infer}).

\begin{table*}[t]
\centering
\caption{Comparison on VersoBench single objects, real captures and NeRF Synthetic.
Hidden denotes the hidden part of the edited region.
Time is the median for one edit run as a fresh process on one RTX 5090 (\cref{sec:supp_timing}).
Once loaded, VersoGS takes 1.2\,s per edit and computes the semantic features (201\,s) and the voxel table (3.5\,s) once per scene. The time of VIRGi includes the fit of its own representation.
Oracle scope is the upper bound of a segmentation with one color map (\cref{sec:supp_single}). CVPR-F denotes CVPR Findings.}
\label{tab:main}
\small
\setlength{\tabcolsep}{1.8pt}
\begin{tabular}{lllcccccccccr}
\toprule
 & \multirow{3}{*}{Method} & \multirow{3}{*}{Venue} & \multicolumn{6}{c}{\cellcolor{blue!10}\textbf{VersoBench, single objects}} & \multicolumn{2}{c}{\cellcolor{orange!18}\textbf{Real captures}} & \cellcolor{green!14}\textbf{NeRF Syn.} & \multirow{3}{*}{\shortstack{Time\\(s)$\downarrow$}} \\
\cmidrule(lr){4-9}\cmidrule(lr){10-11}\cmidrule(lr){12-12}
 & & & \multicolumn{2}{c}{Edited} & Hidden & Full & \multicolumn{2}{c}{Gaussians} & {\footnotesize Human edits} & {\footnotesize Object edits} & Full & \\
\cmidrule(lr){4-5}\cmidrule(lr){6-6}\cmidrule(lr){7-7}\cmidrule(lr){8-9}\cmidrule(lr){10-10}\cmidrule(lr){11-11}\cmidrule(lr){12-12}
 & & & PSNR$\uparrow$ & LPIPS$\downarrow$ & $\Delta E\downarrow$ & PSNR$\uparrow$ & IoU$\uparrow$ & Outside$\downarrow$ & PSNR$\uparrow$ & PSNR$\uparrow$ & PSNR$\uparrow$ & \\
\midrule
 & No edit & -- & 18.74 & 0.203 & 19.60 & 34.21 & 0.000 & -- & 19.73 & 16.95 & 22.78 & -- \\
 & \textcolor{gray}{Oracle scope, one map} & \textcolor{gray}{--} & \textcolor{gray}{26.44} & \textcolor{gray}{0.082} & \textcolor{gray}{\phantom{0}9.45} & \textcolor{gray}{36.39} & \textcolor{gray}{--} & \textcolor{gray}{--} & \textcolor{gray}{--} & \textcolor{gray}{--} & \textcolor{gray}{--} & \textcolor{gray}{--} \\
\midrule
\multirow{2}{*}{2D} & EbSynth~\cite{jamriska2019stylizing} & TOG'19 & 24.26 & 0.205 & 11.11 & 22.67 & -- & -- & 22.54 & 21.64 & 27.20 & 10.7 \\
 & CHROMA~\cite{shin2026chroma} & ICLR'26 & 18.22 & 0.205 & 20.31 & 22.86 & -- & -- & 20.35 & 17.31 & 24.26 & 9.6 \\
\midrule
\multirow{8}{*}{3D} & Inst.\ Colorization~\cite{lieber2026instant} & CVPR-F'26 & 22.31 & 0.173 & 16.73 & 28.97 & 0.094 & 0.839 & 19.26 & 17.59 & 23.71 & \textbf{5.3} \\
 & Baek~\etal~\cite{baek2026texture} & TVCG'26 & 22.74 & 0.135 & 18.40 & 35.54 & 0.384 & 0.509 & 21.18 & 18.62 & 26.36 & 22.9 \\
 & ICE-G~\cite{jaganathan2024iceg} & CVPRW'24 & 22.74 & 0.133 & 13.73 & 33.14 & 0.139 & 0.850 & 22.14 & 21.53 & 26.22 & 35.9 \\
 & Luo~\etal~\cite{luo2024single} & ACM MM'24 & 20.21 & 0.251 & 19.29 & 30.03 & 0.001 & 0.887 & 18.78 & 16.95 & 16.63 & 73.1 \\
 & ReGS~\cite{mei2024regs} & NeurIPS'24 & 22.13 & 0.173 & 14.75 & 22.16 & 0.040 & 0.946 & 18.85 & 20.05 & 25.02 & 141.1 \\
 & ViP3DE~\cite{chen2026vip3de} & AAAI'26 & 14.17 & 0.671 & 27.81 & 15.92 & 0.040 & 0.956 & 13.75 & 16.16 & 13.76 & 259.7 \\
 & Omni-3DEdit~\cite{chen2026omni3dedit} & CVPR'26 & 16.73 & 0.261 & 22.46 & 22.14 & 0.044 & 0.954 & 17.24 & 15.61 & 1.38 & 266.2 \\
 & VIRGi~\cite{mazzucchelli2026virgi} & TPAMI'26 & 22.30 & 0.161 & 15.03 & 23.61 & 0.089 & 0.871 & 22.48 & 22.37 & 30.97 & 1441.3 \\
\midrule
 & VersoGS (Ours) & -- & \textbf{27.97} & \textbf{0.065} & \textbf{8.45} & \textbf{36.47} & \textbf{0.641} & \textbf{0.208} & \textbf{23.39} & \textbf{22.51} & \textbf{31.18} & 9.1 \\
\bottomrule
\end{tabular}
\end{table*}

\section{VersoBench}
\label{sec:bench}

VersoBench measures what a single-image edit does outside the edited view.
It contains two tasks, single-object editing that changes the visible and hidden parts of one object, and repeated-object editing that determines whether other copies should follow the edit.
Its scenes are indoor Blender scenes~\cite{zhu2025imaginarium}, each reconstructed as a 3DGS scene from renderings of the unedited scene.
Each edit comes with one edited view, in which the edited object is partly hidden, and 48 novel views with exact ground truth, also on the surfaces that the edited view does not see (\cref{fig:supp_bench,sec:supp_bench}).

\noindent{\textbf{Single Objects.}}
These edits change the materials of one object, and Blender renders the ground truth with path tracing.
The four edit types are a color gradient over the object, a hue rotation of one part, the removal of a texture, and a composite of the rotation and the gradient.
The test split has 70 edits of 22 objects in 9 scenes, in which a typical object is half hidden in the edited view, and a validation split of 32 edits in 3 other scenes serves for model selection.

\noindent{\textbf{Repeated Objects.}}
A second set recolors the Gaussians of objects with several copies, and its ground truth renders the edited 3DGS scene.
A propagation edit recolors every copy in view, so the hidden copies should follow, and a control edit recolors one copy while another visible copy keeps its color.
The test set has 34 propagation and 15 control edits.

\section{Experiments}
\label{sec:exp}

\subsection{Experimental Setup}
\label{sec:exp_setup}

\noindent{\textbf{Data and Metrics.}}
Besides VersoBench, we evaluate on real captures, namely the human edits of IReNe~\cite{mazzucchelli2024irene} on seven Mip-NeRF 360 scenes~\cite{barron2022mipnerf360} and 14 object edits of real photographs with pseudo ground truth on the same scenes, and on the NeRF Synthetic recoloring set of IReNe (\cref{sec:supp_data}).
Following Baek~\etal~\cite{baek2026texture}, we compute PSNR, SSIM and LPIPS~\cite{zhang2018lpips} over the full image and inside the edited region of every novel view.
On VersoBench, we measure the color difference $\Delta E$ on the visible and the hidden part of the edited region, the changed background, and the IoU of the Gaussians whose color changes with those of the edited object or part (\cref{sec:supp_metrics}).

\noindent{\textbf{Baselines.}}
We compare with ten baselines that take a single edited view (\cref{tab:main}).
Two of them propagate the edit in 2D, seven fit the given 3DGS scene to the edited view or to views propagated or generated from it, and VIRGi fits its own representation of the scene.
All methods edit the same scene from the same edit and allowed cameras, and we re-implement the four methods without released code, and also JointEdit3D~\cite{zhu2026jointedit3d} (\cref{sec:supp_baselines}).

\noindent{\textbf{Implementation.}}
All experiments use one RTX 5090, on which a loaded VersoGS edits a scene in 1.2\,s, with 0.6\,s added by the instance propagation (\cref{sec:supp_timing}).
One trained model, whose training scenes are disjoint from the validation and test scenes, serves all benchmarks without per-scene tuning.
The instance propagation is switched on for the repeated objects and off for the other benchmarks, which report the output of the first two stages (\cref{sec:supp_settings}).
Switched on for them, it extends 5 of 69 validation and real-capture edits that no copy should follow.

\begin{figure}[t]
\centering
\includegraphics[width=\linewidth]{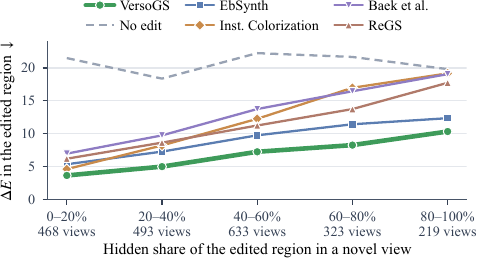}
\caption{Color error in the edited region of the 70 single-object test edits, by the share of the region that the edited view hides.}
\label{fig:hidden_share}
\end{figure}

\subsection{Comparison with Prior Methods}
\label{sec:exp_comparison}

\noindent{\textbf{Completing Single-Object Edits on Hidden Surfaces.}}
The single-object task tests whether an edit reaches hidden surfaces without changing the surrounding scene (\cref{tab:main}).
Baek~\etal, Instant Colorization and Luo~\etal fit surfaces represented in their targets, so the hidden side stays close to its original appearance.
VersoGS transfers color maps directly to hidden Gaussians and matches the ground truth most closely across the edited region and the full image.
Its color error remains the lowest as a larger share of the edited region is hidden from the edited view (\cref{fig:hidden_share}).

\begin{figure*}[t]
\centering
\includegraphics[width=\textwidth]{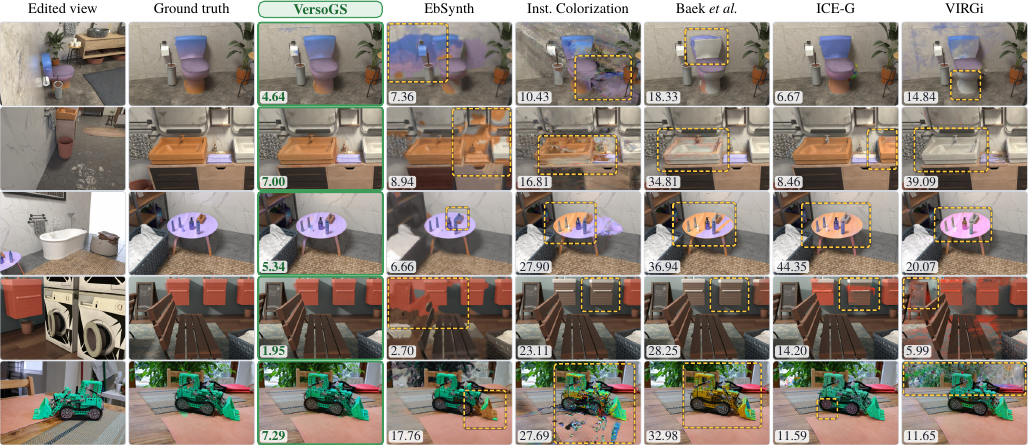}
\caption{Novel views of a gradient, a hue rotation of one part and a composite on single objects (rows 1 to 3), a propagation edit (row 4) and a real capture (row 5).
The numbers give $\Delta E$ inside the edited region, and dashed boxes mark the largest errors (\cref{sec:supp_metrics}).}
\label{fig:qual}
\end{figure*}

Reaching the hidden side also requires the edit to stop at the object boundary.
EbSynth and several fitting methods spread the edit to the background, whereas Baek~\etal preserves much of the scene by also changing little of the edited object.
The edit scope concentrates changes on the intended object or part (\cref{fig:qual}), and local color maps reduce confusion between different targets of identical objects (\cref{sec:supp_twins}).
However, selecting the right Gaussians is not sufficient, since even the ground-truth Gaussians of the edit with one color map, the upper bound of a segmentation, stay below VersoGS (\cref{tab:main}).

\begin{table}[t]
\centering
\caption{Propagation and control edits on the repeated objects of VersoBench.
Hidden denotes the part of the edited region that the edited view does not show, which includes the hidden copies, and Changed bg.\ the share of changed pixels outside this region.}
\label{tab:multi}
\footnotesize
\setlength{\tabcolsep}{2.0pt}
\begin{tabular}{lcccccc}
\toprule
 & \multicolumn{3}{c}{Propagation} & \multicolumn{3}{c}{Control} \\
\cmidrule(lr){2-4}\cmidrule(lr){5-7}
 & Hidden & Edited & Changed & Hidden & Edited & Changed \\
Method & $\Delta E\downarrow$ & PSNR$\uparrow$ & bg.\,(\%)$\downarrow$ & $\Delta E\downarrow$ & PSNR$\uparrow$ & bg.\,(\%)$\downarrow$ \\
\midrule
No edit & 27.58 & 18.48 & \phantom{0}0.0 & 16.13 & 21.90 & \phantom{0}0.0 \\
\midrule
EbSynth & \textbf{11.18} & 24.54 & 70.1 & \phantom{0}9.31 & 26.31 & 66.6 \\
CHROMA & 23.92 & 19.01 & 88.0 & 18.24 & 19.17 & 87.8 \\
\midrule
Inst.\ Colorization & 25.34 & 20.38 & 12.5 & 14.22 & 23.71 & 20.3 \\
Baek~\etal & 26.77 & 20.82 & \phantom{0}\textbf{0.1} & 14.36 & 27.61 & \phantom{0}\textbf{0.3} \\
ICE-G & 11.50 & 25.43 & 13.1 & 11.29 & 25.56 & 11.6 \\
Luo~\etal & 27.10 & 19.66 & 11.2 & 15.24 & 22.88 & 15.4 \\
ReGS & 17.55 & 20.76 & 80.4 & 14.85 & 22.13 & 81.1 \\
ViP3DE & 28.77 & 15.01 & 97.0 & 22.67 & 15.85 & 97.5 \\
Omni-3DEdit & 27.84 & 16.41 & 72.8 & 19.70 & 18.41 & 73.7 \\
VIRGi & 12.47 & 25.62 & 33.2 & \phantom{0}8.57 & 28.04 & 28.0 \\
\midrule
VersoGS (Ours) & 11.40 & \textbf{28.73} & \phantom{0}2.0 & \phantom{0}\textbf{5.43} & \textbf{35.94} & \phantom{0}0.5 \\
\bottomrule
\end{tabular}
\end{table}

\noindent{\textbf{Propagating Edits to Hidden Object Copies.}}
Propagation edits require hidden copies to follow, whereas control edits require a visible copy kept unchanged to stop the extension (\cref{tab:multi}).
None of the ten baselines decides whether the copies follow.
VersoGS reaches the hidden copies with a hidden error close to the lowest (\cref{fig:qual}), while EbSynth, ICE-G and VIRGi, at a similar hidden error, change 6 to 35 times as much background.
In control edits, the unchanged copy raises the unchanged share $r$ and lowers the intent $q$ of \cref{eq:intent}, preventing extension while keeping the edit.

\noindent{\textbf{Generalization to Real Photographs.}}
Real photographs test the transfer from synthetic training.
Without tuning to the test scenes, VersoGS attains the highest PSNR on both sets, inside the edited region and over the full image (\cref{tab:main,tab:supp_real}).
VIRGi comes closest on the object edits, after fitting each scene for 38\,min. In \cref{fig:qual}, VersoGS recolors the toy bulldozer, while prior methods miss parts of it or spread color onto the table.

\noindent{\textbf{Recoloring NeRF Synthetic Scenes.}}
Without fitting a new scene representation, VersoGS matches the full-image PSNR of VIRGi and outperforms all other baselines (\cref{sec:supp_real}).

\begin{table}[t]
\centering
\caption{Ablation on the validation split.
The last group retrains VersoGS with the changed pixels as its only evidence and gives the changed background on single objects, groups of objects and edits of one hue, and how many of 26 propagation edits are extended (\cref{sec:supp_abl_groups,sec:supp_abl_inst}).
Wrong is the wrong-target rate (\cref{sec:supp_metrics}).}
\label{tab:ablation}
\footnotesize
\setlength{\tabcolsep}{3.5pt}
\begin{tabular}{lcccc}
\toprule
 & Changed & \multicolumn{2}{c}{$\Delta E\downarrow$} & Wrong \\
\cmidrule(lr){3-4}
 & bg.\,(\%)$\downarrow$ & Visible & Hidden & (\%)$\downarrow$ \\
\midrule
VersoGS (Ours) & 0.85 & 5.02 & \phantom{0}7.47 & 2.4 \\
\midrule
\rowcolor{black!8}
\multicolumn{5}{l}{\textit{Boundary of the Edit}} \\
\quad w/o support & 1.21 & 5.02 & \phantom{0}7.46 & 2.4 \\
\quad w/o gate & 1.06 & 4.87 & \phantom{0}7.13 & 2.5 \\
\rowcolor{black!8}
\multicolumn{5}{l}{\textit{Hidden Side of the Edited Object}} \\
\quad visible Gaussians only & 0.41 & 6.80 & 14.61 & 5.7 \\
\quad averaged key color change & 0.72 & 6.14 & \phantom{0}8.56 & 3.9 \\
\quad one color map per edit & 0.94 & 5.64 & \phantom{0}9.42 & 8.1 \\
\rowcolor{black!8}
\textit{Unchanged Pixels as Evidence} & Single & Groups & Hue & Copies \\
\quad VersoGS (Ours) & 0.85 & 1.49 & 1.51 & 17 \\
\quad changed pixels only & 0.80 & 3.50 & 4.08 & \phantom{0}2 \\
\bottomrule
\end{tabular}
\end{table}

\begin{figure}[t]
\centering
\includegraphics[width=\linewidth]{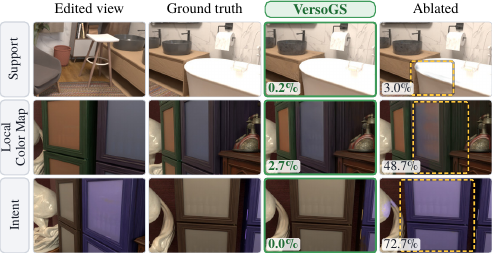}
\caption{Ablation examples on the validation split, with a control edit in row 3.
The numbers give the changed background in rows 1 and 3 and the wrong-target rate in row 2, and dashed boxes mark the largest departures from VersoGS.}
\label{fig:ablation_main}
\end{figure}

\subsection{Ablation Study}
\label{sec:exp_ablation}

\Cref{tab:ablation,fig:ablation_main} ablate the main parts of VersoGS, and \cref{sec:supp_ablation} the other components (\cref{fig:supp_abl_examples}).

\noindent{\textbf{Boundary of the Edit.}}
This group tests whether the edit stops where the user's change stops, which the changed background measures.
A variant retrained with the changed pixels as its only examples lets a Gaussian join the edit when it resembles the changed surfaces, so its result depends on how much of the scene does (last group of \cref{tab:ablation}).
One object is set apart by its geometry and identity, so the changed pixels suffice there, and on the validation edits the variant changes as little background as VersoGS.
A group of objects is more varied, and there the variant changes about twice as much background, while transferring more of the edit.
When the changed surfaces resemble much of the scene, only the kept surfaces show where the edit stops.
At equal transfer, the variant then changes about three times as much background on edits that recolor all surfaces of one hue and, in its two training runs, 17.6\% and 7.3\% against 2.3\% and 2.7\% on three human edits of IReNe that cover about 90\% of the view (\cref{sec:supp_abl_boundary,sec:supp_abl_groups}).
Without the discriminant evidence, the changed background of these three edits grows from 2.3\% to 19.7\%, and without the support or the gate, more validation background changes.

\noindent{\textbf{Hidden Side of the Edited Object.}}
This group tests whether the hidden Gaussians receive the edit in the right color, which the hidden error and the wrong-target rate measure.
Writing the edit only into the visible Gaussians doubles the hidden error, because the hidden side keeps its old color.
A local color map applied to the color of each Gaussian gives lower errors on both sides than an average of the observed color changes.
Because the map of each Gaussian is fitted to nearby keys in the kernel embedding, the two edits on a pair of identical objects stay apart, whereas one map per edit more than triples the wrong-target rate.

\noindent{\textbf{Copies of the Edited Object.}}
The instance propagation decides whether hidden copies follow the edit, which the propagation and control edits test.
Switching it on lowers the hidden error of the test propagation edits from 16.92 to 11.40 and leaves the control edits unchanged (\cref{sec:supp_abl_inst}).
The changed pixels alone do not tell the two kinds apart, since a single copy is changed in 26 of the 34 propagation edits and in all 15 control edits.
Only a copy that the user kept unchanged shows whether hidden copies follow.
A model that ignores the kept copies either extends every edit, including all 15 control edits, or, when its decision is retrained on the changed pixels alone, extends only 2 of these 26 edits, against 17 for VersoGS (\cref{tab:ablation}).

\section{Conclusion}
\label{sec:conclusion}

VersoGS completes a single-image appearance edit inside a 3DGS scene in one forward pass, by comparing every Gaussian with the Gaussians under the changed and the unchanged pixels of the edited view.
It matches the ground truth more closely than ten baselines on the single objects of VersoBench, extends none of the edits in which the user kept a copy unchanged, and edits real captures more accurately than the baselines that edit the given scene.
However, VersoGS changes only the view-independent color of the given Gaussians, so highlights keep their original look.
It also adds or removes no Gaussians, so geometric edits that move, duplicate or delete an object are outside its scope: they uncover surfaces the scene never observed, which have to be generated.
Future work will generate these surfaces and extend the color transfer to view-dependent appearance.

\newpage
\twocolumn[\centering\Large\textbf{\thetitle}\\\vspace{0.5em}Appendix \\\vspace{1.0em}]
\appendix
\crefalias{section}{appendix}
\crefalias{subsection}{appendix}
\setcounter{table}{0}
\setcounter{figure}{0}
\setcounter{equation}{0}
\renewcommand{\thetable}{S\arabic{table}}
\renewcommand{\thefigure}{S\arabic{figure}}
\renewcommand{\theequation}{S\arabic{equation}}
\renewcommand{\dbltopfraction}{0.85}
\renewcommand{\dblfloatpagefraction}{0.4}
\renewcommand{\topfraction}{0.85}
\renewcommand{\floatpagefraction}{0.5}
\setcounter{dbltopnumber}{2}

\section{VersoGS Details}
\label{sec:supp_method}

This section follows \cref{sec:method} part by part, with the same names and symbols.

\subsection{Candidate Gaussians and Seeds}
\label{sec:supp_inputs}

\noindent{\textbf{Colors in the Scene File.}}
The view-independent color of a Gaussian is $\mathbf{c}_i=\mathrm{clamp}(C_0\mathbf{f}_i+\tfrac12,0,1)$, where $\mathbf{f}_i$ holds its degree-0 spherical-harmonic coefficients and $C_0=0.2821$ is the degree-0 harmonic constant~\cite{kerbl3Dgaussians}.
A color change $\Delta\mathbf{c}_i$ is written into the scene file as $\mathbf{f}_i\leftarrow\mathbf{f}_i+\Delta\mathbf{c}_i/C_0$, and every other column of the file is copied unchanged.

\noindent{\textbf{Changed Region and Candidate Gaussians.}}
A pixel belongs to the changed region $D$ when the largest channel difference between $E$ and $I$ exceeds $\tau=6/255$.
For an edit with fewer than 30 changed pixels, VersoGS returns the scene unchanged.
The bounding box is drawn around the dilated region, which is $D$ after an $11\times11$ maximum filter, and is enlarged by 30\% of its width and height on each side.
A side of the box stays open when the dilated region reaches the image border, because the object then continues outside the frame.
Candidates lie at a camera depth above 0.05.
VersoGS also returns the scene unchanged for an edit with fewer than 50 candidates, or with fewer than 10 candidates that project into the dilated region.

\noindent{\textbf{Tokens.}}
The token $\mathbf{x}_i$ has 222 values.
These values are the position of the Gaussian, centered at the median of the candidates in the dilated region and scaled by their median distance to it, the log scale in the same unit, the rotation quaternion with a non-negative real part, the opacity, the color $\mathbf{c}_i$, the norm of the higher-order coefficients per channel, the projected position normalized to $[-1,1]$, the log depth relative to the median depth of the candidates in the dilated region, a flag for projecting into the dilated region, the colors of $I$ and $E$ and their difference, and the DINOv3 features of $I$ and $E$ and their difference.
Image values are sampled bilinearly at the projected center.
Normalizing position, scale and depth by the candidates in the dilated region makes the tokens independent of the scene size.
The DINOv3 ViT-L/16 features~\cite{simeoni2025dinov3} are computed at an image width of 896 pixels and projected on a fixed 64-dimensional basis from principal component analysis (PCA).
The network standardizes the tokens with stored statistics.

\noindent{\textbf{Semantic Features.}}
The 768-dimensional backbone features of the pretrained SceneSplat encoder~\cite{li2025scenesplat} are projected on a fixed 256-dimensional PCA basis to give $\mathbf{s}_i$.
The official inference samples one point per voxel at random and shuffles the serialization orders.
Therefore, one sample with a fixed random seed is computed per scene and reused by every edit of the scene.
Large scenes pass through the encoder in spatial blocks.

\noindent{\textbf{Seeds.}}
The depth buffer stores for every pixel the smallest depth of the centers of the Gaussians with an opacity above 0.3 in its $5\times5$ neighborhood, computed as a minimum filter over the per-pixel minimum depth.
The 3\% tolerance accepts a depth below 1.03 times the buffer.
The same depth-buffer test gives the visibility of every candidate in \cref{eq:newcolor,eq:writeback}.
The edit scope is trained with a single-pixel buffer of all centers.
At inference, the $5\times5$ buffer of opaque centers replaces it, because on scenes with few and large Gaussians the single-pixel buffer marks Gaussians behind the visible surface as visible, and these Gaussians then enter both seed sets.

\subsection{Edit Scope}
\label{sec:supp_scope}

\noindent{\textbf{Edit Vector.}}
Every DINOv3 patch that holds projected candidate centers gives a token with the mean DINOv3 features of $I$ and of $E$ at these centers, their difference, and a 16-dimensional sinusoidal encoding of their mean projected position.
Two transformer layers of width 128 with four heads process these tokens, and attention pooling with a learned query gives $\mathbf{e}\in\mathbb{R}^{128}$.

\noindent{\textbf{Point Transformers.}}
Both point transformers follow the serialized design of Point Transformer V3~\cite{wu2024ptv3} in plain PyTorch.
Each is a U-shaped network with four encoder levels of 64, 128, 256 and 256 channels and two blocks each, three decoder levels with one block each, attention within patches of 1{,}024 points, and grid pooling between levels.
The points are ordered along the z-order curve under three axis permutations, and every other round of blocks shifts the patches by half a patch.
A voxel-mean conditional encoding and an MLP of the relative coordinates inside each patch take the place of the sparse-convolution positional encoding of the original design.
FiLM with $\mathbf{e}$ follows every encoder and decoder level.
The first point transformer reads the tokens with world coordinates.
The second reads the output of the first together with the tokens, with the image position and log depth as coordinates.
The first relates a candidate to its 3D neighborhood, and the second to its place in the edited view.
The geometric feature $\mathbf{g}_i$ concatenates the 64 output channels with 16 token values that describe the candidate's own color and its pixel evidence.
The two point transformers hold 12.0\,M of the 13.0\,M parameters of the network.

\noindent{\textbf{Seed Readout.}}
A seed token concatenates a linear projection of the seed's semantic feature, the first 21 token values, which describe the seed's own parameters and projected position, and a one-hot label of its seed set.
One transformer layer processes the tokens of both seed sets, and each set has its own attention projections.
The query of a candidate is a projection of $[\mathbf{g}_i,\mathbf{s}_i]$.
The two attention outputs are concatenated and projected to 128 values.
A fixed random subset of at most 2{,}048 seeds per set enters the readout.

\noindent{\textbf{Semantic Evidence.}}
With unit-normalized semantic features and the seed means $\bar{\mathbf{s}}_{\mathcal{P}}$ and $\bar{\mathbf{s}}_{\mathcal{N}}$, the semantic evidence of a candidate is $\big[\cos(\mathbf{s}_i,\bar{\mathbf{s}}_{\mathcal{P}}),\ \cos(\mathbf{s}_i,\bar{\mathbf{s}}_{\mathcal{N}}),\ \cos(\mathbf{s}_i,\bar{\mathbf{s}}_{\mathcal{P}})-\cos(\mathbf{s}_i,\bar{\mathbf{s}}_{\mathcal{N}}),\ \mathbf{w}^\top\mathbf{s}_i\big]$.
The last value is the discriminant evidence, and its direction $\mathbf{w}$ is the ridge-regularized linear discriminant of the two seed sets:
\begin{equation}
\mathbf{w}=\big(\bm{\Sigma}_{\mathcal{P}\cup\mathcal{N}}+\lambda_d\mathbf{I}\big)^{-1}\big(\bar{\mathbf{s}}_{\mathcal{P}}-\bar{\mathbf{s}}_{\mathcal{N}}\big),
\label{eq:supp_lda}
\end{equation}
where $\bm{\Sigma}_{\mathcal{P}\cup\mathcal{N}}$ is the covariance of the pooled seed features about their joint mean and $\lambda_d=10^{-2}$.
The seed means and the covariance use the seeds of the readout, and this covariance differs from the size-weighted covariance within the sets only along $\bar{\mathbf{s}}_{\mathcal{P}}-\bar{\mathbf{s}}_{\mathcal{N}}$, so both give the same direction $\mathbf{w}$.
The projection $\mathbf{w}^\top\mathbf{s}_i$ is standardized over the candidates of the edit.
Unlike the difference of the means, the discriminant also uses the spread of both sets, which matters when an edit covers most of the view and few negative seeds exist.

\noindent{\textbf{Candidate Embedding and Heads.}}
The candidate embedding $\mathbf{z}_i$ is the layer-normalized concatenation of $\mathbf{g}_i$ (80 values), the semantic feature $\mathbf{s}_i$ (256), the seed readout (128) and the semantic evidence (4).
The scope head $\mathrm{MLP}_p$ has one hidden layer of 64 units.
The identity head $\mathrm{MLP}_u$ maps $[\mathbf{g}_i,\mathbf{s}_i]$ through a hidden layer of 64 units to a 16-dimensional unit vector.
The maxima of \cref{eq:scope} run over the first 256 seeds of each set of the readout, in a fixed order, and the gain $\beta$ starts at zero in training.

\subsection{Color Transfer}
\label{sec:supp_transfer}

\noindent{\textbf{Keys.}}
The colors $I_k$ and $E_k$ of a key and $I_i$ and $E_i$ of a Gaussian are read at the pixel that holds its projected center.
The key weight is $w_k=\sigma\big((\|E_k-I_k\|_\infty-\tau)/(\tau/2)\big)$, so keys whose pixel barely changed count less.
A fixed stride subsamples the keys to at most 16{,}384.

\noindent{\textbf{Kernel Embedding.}}
The kernel embedding $\bm{\phi}_i\in\mathbb{R}^{24}$ is a linear map $\mathbf{W}$ of $[\mathbf{c}_i,\tilde{\bm{\mu}}_i,\mathbf{s}^{16}_i]$.
The normalized position $\tilde{\bm{\mu}}_i$ subtracts the mean position of the selected Gaussians and divides by the mean of their standard deviations along the three axes, which makes the kernel independent of the size of the object.

\noindent{\textbf{Local Color Map.}}
With $\mathbf{v}_k=[I_k,1]\in\mathbb{R}^4$, $\mathbf{M}_i=[\mathbf{A}_i\ \mathbf{b}_i]^\top$ and $\mathbf{M}_0=[\mathbf{A}_0\ \mathbf{b}_0]^\top$, the fit of \cref{eq:map} solves a $4\times4$ system for every selected Gaussian:
\begin{equation}
\Big(\sum_{k\in\mathcal{K}}a_{ik}\mathbf{v}_k\mathbf{v}_k^\top+\lambda\mathbf{I}\Big)\mathbf{M}_i=\sum_{k\in\mathcal{K}}a_{ik}\mathbf{v}_kE_k^\top+\lambda\mathbf{M}_0,
\label{eq:supp_map}
\end{equation}
with $\lambda=3\cdot10^{-3}$ for colors in $[0,1]$.
One pass of the kernel over the keys gives the weighted moments of all selected Gaussians, and the fit adds no learned parameter.
The map $\mathbf{M}_0$ over all keys solves the same system with the normalized weights $w_k$ in place of $a_{ik}$ and no ridge, and when the keys show too few distinct colors, the pseudo-inverse with a relative tolerance of $10^{-4}$ gives the solution closest to the identity map $[\mathbf{I}\ \mathbf{0}]^\top$.
Writing the pixel change into each Gaussian would shift different colors equally, which is correct only for a constant offset.
For a visible selected Gaussian whose pixel the edit did not change, $E_i=I_i$, so \cref{eq:newcolor} changes only its deviation from the pixel, by $(\mathbf{A}_i-\mathbf{I})(\mathbf{c}_i-I_i)$, and the rendered surface stays close to the colors that the edited view keeps.

\noindent{\textbf{Support.}}
The support of \cref{eq:support} is computed for the selected Gaussians that are not visible.
The support uses all negative seeds rather than the subset of the seed readout, and a fixed stride subsamples them to at most 16{,}384.

\noindent{\textbf{Gate.}}
The gate head $\mathrm{MLP}_\pi$ applies layer normalization to its input $[\mathbf{z}_i,\mathbf{t}]$, where $\mathbf{t}\in\mathbb{R}^6$ holds the mean and standard deviation of $E_k-I_k$ over the keys, and has one hidden layer of 64 units.
The gate $\pi_i=\min(1,2\sigma(\cdot))$ can only weaken the change, and a zero logit keeps the full change.

\subsection{Instance Propagation}
\label{sec:supp_instances}

\noindent{\textbf{Voxel Table.}}
The voxels have an edge of 0.03 scene units, which is 3\,cm in metric scenes.
A voxel stores three quantities of its Gaussians, the mean of their unit-normalized semantic features, their mean color in CIELAB divided by 100, and their mean position.
Averaging over a voxel smooths the semantic features of single Gaussians.
The voxel features are then centered by their mean over the scene and normalized again.
Centering removes the component that all voxels of a scene share, which would otherwise make all voxels look alike.

\noindent{\textbf{Exemplar and Unchanged Set.}}
An exemplar Gaussian is a selected Gaussian whose color before the write-back differs from the color of $I$ at the pixel of its center by less than 0.08 in every channel.
The test applies to visible and hidden Gaussians alike, and it removes selected Gaussians of another surface, such as a table top under a small object, whose color differs from the surface that the view shows at their pixel.
The stage runs only when at least 20 Gaussians pass this test, and otherwise the edit is not extended.
The unchanged set uses a single-pixel buffer of the centers of all Gaussians in front of the camera, so that a copy that the user saw anywhere in the view enters $\mathcal{U}$, and not only a copy among the candidates.
Every voxel is weighted by its number $n_j$ of exemplar or unchanged Gaussians.

\noindent{\textbf{Similarity Terms.}}
The five terms $\mathbf{y}_j$ of voxel $j$ are the cosine of its feature to the weighted mean feature of $\mathcal{X}$, its largest cosine to at most eight exemplar prototypes, the negative distance of its color to the weighted mean color of $\mathcal{X}$, a soft maximum of its cosine to the voxels of $\mathcal{X}$, and the same soft maximum to the voxels of $\mathcal{U}$.
The prototypes, one per four exemplar voxels, are chosen among them by farthest-point sampling on the cosine distance weighted by $n_j$, starting from the voxel closest to the mean feature.
Every term subtracts the lowest weighted decile that the exemplar voxels reach on the same term, so that a voxel matches when it lies inside the range that the exemplar spans.
The soft maximum over a voxel set $\mathcal{S}$ is a weighted log-mean-exp with a temperature $T=0.05$:
\begin{equation}
T\log\frac{\sum_{l\in\mathcal{S}}n_l\,e^{\cos(j,l)/T}}{\sum_{l\in\mathcal{S}}n_l},
\label{eq:supp_softmax}
\end{equation}
where $\cos(j,l)$ is the cosine between two voxel features.

\noindent{\textbf{Intent Statistics.}}
The similarity of a voxel to the exemplar is weighted by $\ell_j=\sigma(50\,y_{j1})$, where $y_{j1}$ is the first similarity term, so $\ell_j$ is close to one inside the range of the exemplar.
The unchanged share of \cref{eq:intent} sums these weights over the visible voxels:
\begin{equation}
r=\frac{\sum_{j\in\mathcal{U}}n_j\ell_j}{\sum_{j\in\mathcal{U}}n_j\ell_j+\sum_{j\in\mathcal{X}}n^{\mathrm{v}}_j\ell_j},
\label{eq:supp_share}
\end{equation}
where $n^{\mathrm{v}}_j$ counts only the exemplar Gaussians that the buffer of $\mathcal{U}$ marks as visible.
The statistics $\mathbf{d}$ describe whether the scene holds another compact region of the same kind.
The regions are the connected components, over the 26 neighbors of a voxel, of the voxels with $m_j>\tfrac12$ together with the exemplar voxels, and the mass of a region is its sum of $m_j$.
The five statistics are the log ratio of the largest region without exemplar voxels to the region of the exemplar, the log of one plus the number of regions with at least a quarter of the mass of the exemplar region, the log ratio of the mass of the exemplar region to the exemplar weight, the weight ratio of the second to the first connected piece of the exemplar minus 0.1, and the log number of exemplar pieces that hold at least 5\% of the exemplar weight.
The third statistic grows when copies stand side by side, and the last two detect an exemplar that already consists of several copies.

\noindent{\textbf{Extension and Color Table.}}
The extended voxels are the voxels with $q\,m_j>\tfrac12$.
The color table $F$ is a $17^3$ lattice with trilinear interpolation.
The table is fitted by least squares to the pairs of colors of the selected Gaussians before and after the write-back, with a ridge towards the identity table whose weight grows in proportion to the number of pairs, $10^{-2}$ for $2.4\cdot10^{5}$ pairs, and solved directly by a Cholesky factorization of its normal equations.
Lattice values are clamped to $[0,1]$, and lattice points that no pair reaches stay at the identity.
The Gaussians of the extended voxels outside the selection receive $F(\mathbf{c}_i)-\mathbf{c}_i$, and the selected Gaussians keep the change of \cref{eq:writeback}.

\subsection{Training}
\label{sec:supp_train}

\noindent{\textbf{Scope Stage.}}
The first stage trains all parts of \cref{sec:scope}.
A weighted binary cross-entropy compares $p_i$ with the membership of each candidate in the edited object or part.
A hinge term keeps the scores of non-members below those of members.
A cross-entropy trains an auxiliary visibility head $v_i=\sigma(\mathrm{MLP}_v(\mathbf{z}_i))$ against the visibility of each candidate in the edited view.
An $\ell_1$ term compares the color that an auxiliary transfer head writes back with the target color.
Candidates in contact zones, where Gaussians of two objects fall into neighboring cells of a coarse grid, count six times in the scope loss, because many false selections fall there.
The identity embedding is trained with a contrastive cross-entropy over the object instances of a scene, in which every sampled Gaussian must lie closer to the mean embedding of its own instance than to that of any other instance.
Half of these samples come from contact zones.

\noindent{\textbf{Color Stage.}}
The second stage freezes the first and trains the kernel embedding and the gate together with an auxiliary local head.
In this stage, the transfer takes a simpler form.
The local head predicts a color change $\hat{\bm{\delta}}_i=\mathrm{MLP}_\delta(\mathbf{z}_i)$ for every candidate.
The keys are the selected and changed candidates with $v_k>\tfrac12$, and the kernel of \cref{eq:key} averages their predictions, $\bar{\bm{\delta}}_i=\sum_k a_{ik}\hat{\bm{\delta}}_k$.
The change of a candidate is $\Delta_i=\pi_i\big(v_i\hat{\bm{\delta}}_i+(1-v_i)\bar{\bm{\delta}}_i\big)$, where the gate statistics $\mathbf{t}$ are taken over the predictions $\hat{\bm{\delta}}_k$ of the keys, and the change is written back as $\mathbf{c}_i+p_i\Delta_i$.
A synthetic edit gives a target change $\Delta^{*}_i$ for every Gaussian.
The loss on synthetic edits penalizes the $\ell_1$ deviation from $\Delta^{*}_i$ of the change $\Delta_i$ on the members of the edited object, of the local estimate $\hat{\bm{\delta}}_i$ on visible members and of the transferred change $\bar{\bm{\delta}}_i$ on hidden members, and it penalizes any change on non-members.
A Blender edit gives ground-truth images.
The rendering loss on these edits renders the scene with and without the predicted change in four ground-truth views, compares the rendered change with the ground-truth change inside the edited region, and penalizes any rendered change outside the edited region.
This loss is the only step of VersoGS that renders the scene.

\noindent{\textbf{From Training to Inference.}}
At inference, the transfer takes the form of \cref{sec:transfer} with the same weights.
The depth-buffer test of \cref{sec:supp_inputs} replaces the predicted visibility $v_i$.
The observed pixel changes replace the predictions $\hat{\bm{\delta}}$ for the keys, for the visible Gaussians and for the gate statistics.
The local color map of \cref{eq:map} replaces the kernel average, the support of \cref{eq:support} removes the hidden Gaussians with $\rho_i<0$, and the scope acts as a binary selection.
No auxiliary head is used at inference.

\noindent{\textbf{Instance Stage.}}
The third stage freezes everything above and trains the thirteen scalars of \cref{eq:intent} with two binary cross-entropies.
The first compares $m_j$ with the voxels of all copies of the edited object, with the positive voxels reweighted in every edit.
The second compares $q$ with a label that is one when the edit recolors every copy and zero when it recolors a unique object or one of several copies.

\noindent{\textbf{Optimization and Data.}}
The scope stage is trained for 12k steps with a learning rate of $2\cdot10^{-4}$ and a cosine schedule, and the color stage for 6k steps with a learning rate of $5\cdot10^{-4}$, both with AdamW on one GPU.
On one RTX 5090, the scope stage takes about 2.4\,h and the color stage about 1\,h.
The synthetic edits, which apply color functions and spatial patterns to objects, cover 13 scenes and single objects, and the Blender edits are 683 multi-view edits, all in scenes outside the validation and test scenes of VersoBench.
The Blender edits apply the four edit types of \cref{sec:supp_bench} to objects of the training scenes, with the colors of the ramp drawn at random and the angle of the hue rotation drawn uniformly from the full hue circle.
The instance stage uses Adam for 600 steps on 299 edits in these scenes, including edits of unique objects, the repeated-object edits of \cref{sec:supp_bench} and their single-copy variants.

\subsection{Inference Procedure}
\label{sec:supp_infer}

Once per scene, VersoGS computes the semantic features and the voxel table.
For every edit, it then runs six steps.
\begin{enumerate}
\item Compute the changed region $D$, the candidates, their tokens and the two seed sets (\cref{sec:supp_inputs}).
\item Compute the edit vector $\mathbf{e}$ from the DINOv3 features of $I$ and $E$.
\item Run the two point transformers, the seed readout, the semantic evidence and the identity head, and compute $p_i$ with \cref{eq:scope}.
\item Select the keys, compute $\bm{\phi}_i$, the local color maps of \cref{eq:map,eq:newcolor}, the support of \cref{eq:support} and the gate, and write back with \cref{eq:writeback}.
\item With the instance propagation switched on, build the exemplar and the unchanged set, compute $m_j$ and $q$ with \cref{eq:intent}, and write $F(\mathbf{c}_i)-\mathbf{c}_i$ into the extended voxels when $q>\tfrac12$.
\item Write the new degree-0 coefficients into the scene file.
\end{enumerate}
The per-candidate parts run in chunks of candidates and of point-transformer patches, which bounds the memory for millions of candidates and does not change the result.

\section{VersoBench Details}
\label{sec:supp_bench}

\begin{figure}[t]
\centering
\includegraphics[width=\linewidth]{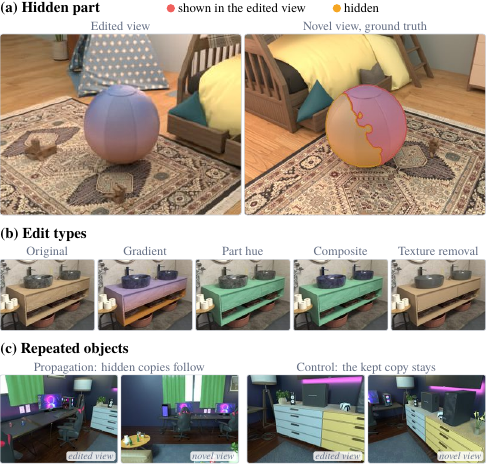}
\caption{Overview of VersoBench.
(a) The ground truth of a novel view covers the part of the edited region that the edited view shows (red) and the part that it hides (orange).
(b) The four edit types of single objects.
(c) A propagation edit recolors every copy in view, and a control edit recolors one copy while another visible copy keeps its color.}
\label{fig:supp_bench}
\end{figure}

This section details the construction of VersoBench, and \cref{fig:supp_bench} shows the hidden part of an edited object, the four edit types and the two kinds of repeated-object edits.
The NeRF Synthetic recoloring set of IReNe~\cite{mazzucchelli2024irene} (\cref{sec:supp_data}) also renders ground truth from many views, for five single objects that are scored over the full image.
VersoBench instead edits an object or a part inside a room, labels the part of the edited region that the edited view hides and the Gaussians that the edit concerns, and adds repeated objects.

\noindent{\textbf{Scenes.}}
VersoBench uses twelve indoor scenes of Imaginarium~\cite{zhu2025imaginarium}.
The nine test scenes are bathrooms 02, 03 and 04, children's rooms 01, 02 and 03, game rooms 01 and 02, and laundromat 01.
The three validation scenes are bathroom 01, casino 01 and florist shop 01.
VersoGS is trained on 13 other scenes of the same collection (\cref{sec:supp_train}), namely bathrooms 05 and 06, casinos 02 and 03, children's room 04, florist shop 02, game room 03, laundromat 02 and supermarkets 01 to 05.

\noindent{\textbf{Rendering and Reconstruction.}}
Every scene is rendered in Blender with Cycles path tracing at $512\times384$ pixels, with 64 samples per pixel, denoising and a fixed seed.
Its 98 cameras stand inside the room and sweep around the candidate objects of the scene, with a horizontal field of view of 69 degrees and about 20 degrees between adjacent views.
Each rendering also stores the depth and the object and material index passes, from which the masks and labels below are computed.
Each scene is reconstructed as a 3DGS scene from its 98 renderings before any edit, with 30k iterations.
The test scenes hold 0.98 to 1.88 million Gaussians (median 1.29 million), and the validation scenes 1.17 to 2.09 million.

\noindent{\textbf{Inputs of an Edit.}}
An edit provides the reconstructed scene with its cameras and the original and edited views from one even-numbered camera.
On the single objects, these two views are the Blender renderings before and after the edit, the same for every method.
With the edit transferred onto the rendering of the reconstructed scene instead, as on the real captures (\cref{sec:supp_data}), VersoGS attains a PSNR of 27.89\,dB inside the edited region and 36.44\,dB over the full image, against 27.97 and 36.47, and still leads on all six metrics of \cref{tab:main}.
A method may also render the reconstructed scene from 20 allowed cameras, which are the camera of the edited view and 19 cameras interpolated along the trajectory.
The 48 novel views for evaluation are the other even-numbered cameras, and none of the allowed cameras coincides with them.

\noindent{\textbf{Single-Object Edits.}}
An object is an item together with the meshes that belong to it, such as a shelf with the vases on it.
Each edit changes the base color of the materials of the object in Blender, so that shading, shadows and reflections follow the edit.
The gradient blends the base color in the color mode of Blender, which keeps the lightness of the original color and texture, with a ramp along the height of the object from orange $(0.90,0.35,0.05)$ at its bottom to blue $(0.10,0.30,0.95)$ at its top, in linear RGB.
The hue rotation of one part rotates the hue of the part by 120 degrees, and colors without a clear hue, such as white or grey, turn orange instead.
The part is the mesh with the second largest bounding box when the object has several meshes, and otherwise the second material of its mesh.
The texture removal replaces every base color that an image texture drives with the mean albedo of the texture, while normal, bump and roughness maps stay, so the shading of the surface remains.
The composite applies the hue rotation to the part and the gradient to the rest of the object.

\noindent{\textbf{Single-Object Test Split.}}
The test scenes hold 27 candidate objects, and 22 of them pass the audit of their Gaussians described below.
For each object, the edited view is the even-numbered camera in which the object covers 1.5 to 30\% of the image and the share of its Gaussians that the view hides is closest to one half.
Objects without a separate part receive only the gradient and the texture removal, which gives 76 edits.
Six hue rotations of one part are removed, five because the part is hidden in the edited view, which then shows no change, and one because this edit was not built.
As a result, the test split has 22 gradients, 10 hue rotations of one part, 22 texture removals and 16 composites.
In the edited view, a test object covers 2.7 to 24\% of the image (median 5.3\%), and 34 to 59\% of its surface is hidden (median 50\%).

\noindent{\textbf{Ground Truth and Labels.}}
For each of these novel views, the ground truth holds the renderings before and after the edit, the mask of the edited object or part, and the depth.
A visibility label marks every pixel of the object as visible or hidden in the edited view.
The pixel is back-projected with its depth and projected into the edited view, where it counts as visible when its depth $z$ there differs from the rendered depth by less than $0.03+0.02z$ scene units.
The edited region of a view is the set of pixels where the rendering after the edit differs from the rendering before it by more than a just noticeable difference ($\Delta E_{00}>2.3$), restricted to the object and to surfaces that the edit changes indirectly.
These surfaces, such as reflections of the object, are the pixels more than 8 pixels away from the masks where the two renderings differ by more than 0.05, and the restriction removes the sampling noise of two path-traced renderings elsewhere.
The Gaussians of the edited object or part are found from the masks of the renderer over all 98 views, and they serve as ground truth for the edited scene itself.
The audit keeps an object only if these Gaussians form a reliable ground truth, with a coverage map that matches the object mask at an IoU of at least 0.9 and a hue rotation that changes few pixels that the same rotation in Blender keeps unchanged (at most 10\%).

\noindent{\textbf{Validation Split.}}
The validation split is built in the same way and has 32 edits of 9 objects in the three validation scenes.
Two of these scenes also hold eight pairs of identical objects.
For each pair, one edit rotates the hue of one object by 120 degrees and keeps the other unchanged, and a second edit rotates the hues of the two objects by 120 degrees in opposite directions.
These pairs test whether an edit stays on the edited object next to an identical one, and they serve for model selection and ablations.

\noindent{\textbf{Repeated-Object Edits.}}
A repeated object is a set of Blender duplicates of one model, excluding walls, floors and ceilings.
Every Gaussian receives an instance label by voting over the 98 views.
Its center is projected into each view, it counts as visible when its depth lies within 3\% of the rendered depth, and it then votes for the instance index of its pixel.
The label is the instance with the most votes if it has at least two votes and at least half of the visible views, and no instance otherwise.
In the test scenes, every repeated object whose copies each span at least 500 voxels of 3\,cm is edited, which gives edits in five scenes.
A propagation edit changes the view-independent color of every Gaussian of every copy, either by a 120-degree hue rotation in the YIQ color space, which keeps the luminance, or by a tint $\mathbf{c}_i\leftarrow0.4\,\mathbf{c}_i+0.6\,\mathbf{t}$ toward red $(0.80,0.28,0.20)$, blue $(0.20,0.35,0.85)$ or green $(0.25,0.70,0.30)$.
Its edited view is an even-numbered camera in which at least one copy is clearly visible, with at least 400 pixels, at least one copy is hidden, with at most 20 pixels, and no copy lies in between.
Among these cameras, the one with the most pixels of the copies is chosen.
An object can receive several edited views that show different numbers of its copies.
A control edit uses a camera in which at least two copies are clearly visible and rotates the hue of the most visible copy alone.
The edited view and the ground truth are renderings of the edited 3DGS scene, so they are exact, and the edited region is the set of pixels where the ground truth differs from the rendering of the unedited scene by $\Delta E_{00}>2.3$.
The test set covers 15 repeated objects with 2, 3 or 10 copies and has 34 propagation edits, 17 hue rotations and 17 tints, and 15 control edits.
In the edited views of the propagation edits, 1 to 8 copies are visible and 1 to 6 hidden, and 26 of the 34 edits show a single copy.
A further 20 propagation edits of small repeated objects with at least three copies, in four test scenes, use the camera that shows the most of the copies.
The validation scenes give 20 edits for model selection, and ten training scenes give 113 edits, 84 propagation and 29 control edits, for training.

\noindent{\textbf{Release.}}
VersoBench will be released with its renderings, depth maps, masks, labels, reconstructed scenes and edits, under the license of the source scenes (CC BY-NC-SA 4.0).
The code and the trained model of VersoGS and the re-implementations of the prior methods will be released together with the benchmark.

\section{Experimental Settings}
\label{sec:supp_settings_all}

This section gives the evaluation data beyond VersoBench, the metrics, and the settings of VersoGS and of the prior methods in \cref{sec:exp}.

\subsection{Evaluation Data}
\label{sec:supp_data}

\noindent{\textbf{Human Edits of IReNe.}}
IReNe~\cite{mazzucchelli2024irene} edits one photograph of each of seven Mip-NeRF 360 scenes~\cite{barron2022mipnerf360} by hand and provides ten test photographs per scene with the same edit, also made by hand, as ground truth.
The edited photograph itself is not evaluated, also on the garden scene, where IReNe lists it among the test photographs.
The edited region of a test photograph is the set of pixels that differ from the original photograph by more than $2/255$ in some channel.
All methods edit the public 3DGS reconstructions of these scenes~\cite{kerbl3Dgaussians}.
Following IReNe, every method, VersoGS included, receives the edit transferred onto the rendering $I_0$ of the scene from the camera of the edited photograph, $E'=\mathrm{clip}(I_0+E-I)$, where $I$ and $E$ are the photograph before and after the edit.

\noindent{\textbf{Object Edits of Real Photographs.}}
On the same seven scenes, one object per scene is edited in one photograph in two ways, a hue rotation by 120 degrees and a brick-red tint, which gives 14 edits.
The pseudo ground truth applies the same color change to renderings of the scene in 24 novel views, inside object masks that SAM~\cite{kirillov2023sam} predicts in every view and that are voted across views.
As on IReNe, every method, VersoGS included, receives the edit transferred onto the rendering of the scene.
VersoGS can also read the photograph before and after the edit itself, which raises its PSNR from 22.51 to 23.03\,dB inside the edited region and from 31.78 to 32.12\,dB over the full image (last row of \cref{tab:supp_real}).

\noindent{\textbf{NeRF Synthetic Recoloring Set.}}
IReNe also recolors five NeRF Synthetic scenes~\cite{mildenhall2020nerf}, hotdog, ficus, mic, lego and drums, in Blender and provides one recolored training view and 200 recolored test views per scene.
Every scene is reconstructed as a 3DGS scene from its 100 original training images with the official code~\cite{kerbl3Dgaussians}.
Every method receives the recolored view, and the results are composited on white and scored over the full image, as in IReNe.
VersoGS reads this view transferred onto the rendering $I_0$, as on the human edits.
The pairs of identical objects and the small repeated objects belong to VersoBench and are described in \cref{sec:supp_bench}.

\subsection{Metrics}
\label{sec:supp_metrics}

\noindent{\textbf{Image Metrics.}}
PSNR, SSIM and LPIPS~\cite{zhang2018lpips} compare the renderings of the edited scene with the ground truth over the full image and inside the edited region, following Baek~\etal~\cite{baek2026texture}.
On VersoBench and on the object edits of real photographs, the edited region is the set of pixels whose ground truth differs from the rendering before the edit by more than a just noticeable difference ($\Delta E_{00}>2.3$, \cref{sec:supp_bench}).
The color error $\Delta E$ is the CIE76 color difference between a rendering and the ground truth, averaged over the pixels of a region.
The visibility label of VersoBench assigns every pixel of the edited region to its visible or its hidden part.
The changed background is the share of the pixels outside the edited region whose color changes by more than $\Delta E_{00}=2.3$ through the edit, and around a pair of identical objects it is computed over the pixels outside both objects.
On the single objects, a view counts for a region only if the region covers at least 50 pixels in it.

\noindent{\textbf{Identical Objects.}}
When one edited view gives different targets to two identical objects, the wrong-target rate is the share of the pixels of the second object whose color is closer to the target of the first object than to its own target.
When only the first object is edited, the change of the kept object is the color difference $\Delta E$ of the second object between the renderings before and after the edit.
In sequential edits, the second edit is applied to the scene produced by the first edit.

\noindent{\textbf{View Consistency.}}
The adjacent-view residual measures how consistently the error behaves along the camera path.
The error image of a novel view is re-projected into the adjacent view with the depth of the scene, as the warping error of Lai~\etal~\cite{lai2018learning} does with optical flow, and the residual is the change of the error on the edited object.
The 95th percentile of $\Delta E$ inside the edited region over the novel views measures the worst views of a path.

\noindent{\textbf{Gaussian-Level Metrics.}}
A Gaussian counts as changed when its view-independent color moves by more than a just noticeable difference, and the ground truth is the set of Gaussians of the edited object or part from \cref{sec:supp_bench}.
The IoU compares the changed Gaussians with this set, the hidden recall is the share of the members hidden in the edited view that change, the outside share is the fraction of the total color change that falls on other Gaussians, and the view-dependent share is the fraction of the change written into the higher-order spherical-harmonic coefficients.
Methods that add or remove Gaussians are matched to the input Gaussians by their nearest centers, and their view-dependent share is not defined.
The 2D methods produce no scene and have no Gaussian-level metrics.

\noindent{\textbf{Dashed Boxes in the Figures.}}
In the qualitative figures, dashed boxes mark where a result departs most from its reference, by one rule for all methods, VersoGS included.
Inside the edited region, the reference is the ground truth, and outside it the rendering of the unedited scene.
In the ablation figures, the reference is the result of VersoGS.
A box encloses an area in which the mean $\Delta E$ over a window of a tenth of the view width exceeds 15, and a result that fails over the whole view receives no box.

\noindent{\textbf{Averaging and Statistics.}}
The single-object metrics are averaged over the edits of each type and then over the four types.
The metrics of the repeated objects and of the identical objects are averaged over edits, and those of the real captures and NeRF Synthetic over scenes.
Confidence intervals are 95\% bootstrap intervals that resample scenes.
The full-image PSNR of the repeated objects is computed from the mean squared error over all novel views of an edit.

\subsection{VersoGS Settings}
\label{sec:supp_settings}

All results use the final weights of \cref{sec:supp_train}, the same for every benchmark.
The instance propagation is switched off on the single objects, the identical objects, the real captures and NeRF Synthetic, where the results are the output of the edit scope and the color transfer, and switched on for the repeated objects, where it runs after them.
Switched on for them, it extends 5 of the 69 validation and real-capture edits.
The semantic features use a fixed random seed (\cref{sec:supp_inputs}), these features and the voxel table are computed once per scene, and every run of VersoGS uses one RTX 5090 GPU.

\subsection{Baselines}
\label{sec:supp_baselines}

\noindent{\textbf{Methods.}}
EbSynth~\cite{jamriska2019stylizing} propagates the edited view to every novel view in 2D, and CHROMA~\cite{shin2026chroma}, a feed-forward network that harmonizes the appearance of a set of views, takes the edited view as its reference.
Neither method produces a 3D scene.
Instant Colorization~\cite{lieber2026instant}, Baek~\etal~\cite{baek2026texture}, ICE-G~\cite{jaganathan2024iceg}, Luo~\etal~\cite{luo2024single}, ReGS~\cite{mei2024regs}, ViP3DE~\cite{chen2026vip3de} and Omni-3DEdit~\cite{chen2026omni3dedit} edit the given 3DGS scene by fitting it to the edited view or to views propagated or generated from it.
VIRGi~\cite{mazzucchelli2026virgi} fits its own representation to the renderings of the scene from the allowed cameras and tunes its color network on the edited view, so its images include the error of this fit.
Its Gaussian-level metrics use the diffuse color that its color network predicts for each Gaussian, without the view-dependent term, and are measured in a second run whose PSNR inside the edited region differs by 0.01\,dB.
VIRGi is run on VersoBench, on the human edits of IReNe, on the object edits of real photographs and on NeRF Synthetic.
JointEdit3D~\cite{zhu2026jointedit3d}, a feed-forward generative editor that takes a source video and one edited frame, is evaluated in addition on the single objects of VersoBench (\cref{tab:supp_generative}).
As the 2D methods, it outputs frames and no 3DGS scene, so its frames are compared with the ground truth directly.
Text-driven editors~\cite{haque2023instructnerf2nerf,chen2024gaussianeditor} take an instruction, object-level editors~\cite{zheng2026splatpainter,gat2026shapeup} edit a single object from images of it, and palette methods~\cite{gong2023recolornerf,chao2026reparamgs} edit a few palette colors of the scene, so these methods take other inputs than an edited view of a scene.

\noindent{\textbf{Official Code.}}
EbSynth, CHROMA, Instant Colorization, ReGS, ViP3DE and Omni-3DEdit run with their official code and default settings.
ViP3DE propagates the edit as a video and receives the exact cameras of the scene, and its renderings of the unedited scene match those of the benchmark at 58.9\,dB on the 20 allowed cameras.
The allowed cameras lie 20 to 25 degrees apart, so the video model propagates the edit across large changes of view.

\noindent{\textbf{Re-Implementations.}}
Baek~\etal, ICE-G, Luo~\etal and VIRGi had released no code by 27 October 2026, so they are re-implemented from their papers, and these re-implementations will be released with the benchmark (\cref{sec:supp_bench}).
Baek~\etal runs the steps of the paper with its settings, 10 views, 75 optimization steps per image, which the paper gives as 70 to 80, and its threshold, interval and loss weight of 0.01, 20 steps and 0.2.
This re-implementation departs from the paper in three points.
Correspondences between views come from re-projection with the depth of the scene instead of image matching and triangulation, no Gaussians are added because the scenes are dense reconstructions of 30k iterations, and the mask of changed pixels uses the threshold given below.
ICE-G implements the color path of the method, with segments from SAM~\cite{kirillov2023sam}, matching of segments across views with DINO features, the transfer of hue and saturation to the matched segments, and a fine-tuning of the scene for about 2000 steps on about 20\% of the views, as in the paper.
It omits the texture path, which color edits do not use, and applies no cap on the number of segments, a setting that the paper does not state.
Luo~\etal implements the texture stage with the loss weights and the 4000 steps of the paper.
The coarse stage and its transport loss, designed for edits that deform geometry, are omitted because the edits move no geometry, and the number of neighbors, which the paper does not give, is 8.
VIRGi trains its hash grid and color network from scratch on the images of every scene.
Its geometry is the official 3DGS reconstruction instead of the compact representation of the paper, its grid size and learning rates are the defaults of that representation for real scenes, and three details that the paper does not specify are chosen here, namely how the edit enters the color network, the schedule of its loss weight, and which layers an edit tunes.
On NeRF Synthetic, VIRGi follows its paper's protocol and attains a PSNR, SSIM and LPIPS of 30.97, 0.968 and 0.039, against 31.65, 0.971 and 0.027 in the paper.
JointEdit3D had released no code or weights by 17 November 2026, so it is re-implemented from its paper on the public Gen3R model~\cite{huang2026gen3r}.
Its SceneAnchor branch is trained on the appearance edits of SceneEdit3D-15K for 2000 steps with a batch size of 1 on one GPU, against 10k steps on eight GPUs with a batch size of 10 each in the paper, and it samples with the five steps of the paper and an empty text prompt.
On the 14 appearance edits of its own benchmark, under the protocol of its paper, this model attains a PSNR of 29.59\,dB inside the edited region and 31.23\,dB on the background, against 27.67 and 33.80 in the paper.
Its source video for a novel view holds the renderings of the unedited scene along a camera path of 49 frames that is interpolated from the edited view to that view, with the edited view as the reference frame, and the last generated frame is its output for that view.
As the 2D methods, it receives unedited renderings beyond the 20 allowed cameras, whereas the methods that edit the scene render it only from these cameras (\cref{sec:supp_bench}).
A video is generated for every novel view, so this evaluation covers six novel views per edit, taken at even steps of the novel views ordered by their rotation from the edited view, and \cref{tab:supp_generative} scores No edit and VersoGS on the same six views.
With the 49 views of the benchmark as a single source video instead, in which consecutive views lie far apart, its PSNR inside the edited region on these six views is 16.59\,dB.
With the continuous videos, JointEdit3D exceeds No edit inside the edited region, remains 6.37\,dB below VersoGS and changes 86.6\% of the background.

\begin{table}[t]
\centering
\caption{Generative editors on the single objects of VersoBench.
Edited and Full are the PSNR inside the edited region and over the full image, Hidden is the color error on the hidden part of the edited region, and Changed bg.\ is the changed background (\cref{sec:supp_metrics}).
The upper rows use the 48 novel views of every edit and the lower rows the six novel views on which JointEdit3D, our re-implementation, is evaluated.}
\label{tab:supp_generative}
\footnotesize
\setlength{\tabcolsep}{3.5pt}
\begin{tabular}{lcccc}
\toprule
 & Edited & Hidden & Full & Changed \\
Method & PSNR$\uparrow$ & $\Delta E\downarrow$ & PSNR$\uparrow$ & bg.\,(\%)$\downarrow$ \\
\midrule
\multicolumn{5}{l}{\emph{48 novel views per edit}} \\
No edit & 18.74 & 19.60 & 34.21 & \phantom{0}0.0 \\
ViP3DE~\cite{chen2026vip3de} & 14.17 & 27.81 & 15.92 & 96.9 \\
Omni-3DEdit~\cite{chen2026omni3dedit} & 16.73 & 22.46 & 22.14 & 70.6 \\
VersoGS & \textbf{27.97} & \phantom{0}\textbf{8.45} & \textbf{36.47} & \phantom{0}\textbf{1.2} \\
\midrule
\multicolumn{5}{l}{\emph{Six novel views per edit}} \\
No edit & 18.95 & 19.35 & 34.37 & \phantom{0}0.0 \\
JointEdit3D~\cite{zhu2026jointedit3d} & 21.35 & 13.77 & 21.78 & 86.6 \\
VersoGS & \textbf{27.72} & \phantom{0}\textbf{8.52} & \textbf{36.42} & \phantom{0}\textbf{1.2} \\
\bottomrule
\end{tabular}
\end{table}

\noindent{\textbf{Masks of Changed Pixels.}}
Baek~\etal{} edit the pixels where the edited view differs from the rendering of the unedited scene, and ICE-G takes the same mask.
A Blender rendering or a photograph differs from the rendering of the reconstruction everywhere by a small amount.
Therefore, on the single objects and the real captures, both re-implementations threshold the largest channel difference at $\max(2/255,\ m+4\cdot1.4826\,\mathrm{MAD})$, with $m$ its median over the view and MAD its median absolute deviation.
On the repeated objects, whose edited views are renderings of the edited 3DGS scene and may change more than half of the pixels, they keep the rule of the paper with a threshold of $2/255$ for 8-bit rounding.
With this rule on the single objects as well, the PSNR and LPIPS of both methods inside the edited region stay the same, their full-image PSNR changes by at most 0.08\,dB and their hidden error by 0.01, and their Gaussian metrics become slightly worse, with an IoU of 0.373 against 0.384 for Baek~\etal{} and of 0.136 against 0.139 for ICE-G.

\subsection{Timing Protocol}
\label{sec:supp_timing}

The time in \cref{tab:main} is the median wall-clock time of one edit run as a fresh process, with all libraries, models and inputs loaded inside the timed call.
It is measured on eight test edits for EbSynth, CHROMA, Instant Colorization, Baek~\etal and ICE-G, on four for Luo~\etal, ReGS, ViP3DE and Omni-3DEdit, and on the eight edits with three repetitions each for VersoGS.
All methods run on one RTX 5090 GPU, the prior methods and VersoGS on two machines.
Once its model is loaded, VersoGS takes 1.2\,s per edit over the same runs, and the instance propagation adds 0.6\,s (median over the 20 validation edits of the repeated objects).
Once per scene, the semantic features take 201\,s, and the voxel table is built in 3.5\,s from the Gaussians and these features and then loads in 1.7\,s (median over the five test scenes).
VIRGi fits its own representation before the first edit of a scene, in 1438\,s for the scene of the timed edits, in 21 to 39\,min over the test scenes of VersoBench and in 38\,min on average over the seven real scenes, and then edits in 3.1\,s, measured inside its own run without loading.
Its time in \cref{tab:main}, 1441.3\,s, covers this fit and one edit run as a fresh process, as for the other methods.

\section{Additional Results}
\label{sec:supp_results}

\subsection{Single Objects}
\label{sec:supp_single}

\begin{table*}[t]
\centering
\caption{All image metrics on the single objects of VersoBench.
Full denotes the whole image, Edited the edited region, and Hidden the part of the edited region that the edited view does not show.}
\label{tab:supp_single}
\small
\setlength{\tabcolsep}{5pt}
\begin{tabular}{lccccccc}
\toprule
 & \multicolumn{3}{c}{Full} & \multicolumn{3}{c}{Edited} & Hidden \\
\cmidrule(lr){2-4}\cmidrule(lr){5-7}
Method & PSNR$\uparrow$ & SSIM$\uparrow$ & LPIPS$\downarrow$ & PSNR$\uparrow$ & SSIM$\uparrow$ & LPIPS$\downarrow$ & $\Delta E\downarrow$ \\
\midrule
No edit & 34.21 & 0.977 & 0.028 & 18.74 & 0.827 & 0.203 & 19.60 \\
\midrule
EbSynth~\cite{jamriska2019stylizing} & 22.67 & 0.789 & 0.345 & 24.26 & 0.812 & 0.205 & 11.11 \\
CHROMA~\cite{shin2026chroma} & 22.86 & 0.941 & 0.067 & 18.22 & 0.823 & 0.205 & 20.31 \\
\midrule
Instant Colorization~\cite{lieber2026instant} & 28.97 & 0.917 & 0.094 & 22.31 & 0.795 & 0.173 & 16.73 \\
Baek~\etal~\cite{baek2026texture} & 35.54 & 0.977 & 0.025 & 22.74 & 0.849 & 0.135 & 18.40 \\
ICE-G~\cite{jaganathan2024iceg} & 33.14 & 0.968 & 0.039 & 22.74 & 0.848 & 0.133 & 13.73 \\
Luo~\etal~\cite{luo2024single} & 30.03 & 0.938 & 0.090 & 20.21 & 0.748 & 0.251 & 19.29 \\
ReGS~\cite{mei2024regs} & 22.16 & 0.799 & 0.204 & 22.13 & 0.756 & 0.173 & 14.75 \\
ViP3DE~\cite{chen2026vip3de} & 15.92 & 0.629 & 0.632 & 14.17 & 0.487 & 0.671 & 27.81 \\
Omni-3DEdit~\cite{chen2026omni3dedit} & 22.14 & 0.798 & 0.185 & 16.73 & 0.696 & 0.261 & 22.46 \\
VIRGi~\cite{mazzucchelli2026virgi} & 23.61 & 0.843 & 0.183 & 22.30 & 0.829 & 0.161 & 15.03 \\
\midrule
VersoGS & \textbf{36.47} & \textbf{0.979} & \textbf{0.022} & \textbf{27.97} & \textbf{0.919} & \textbf{0.065} & \textbf{8.45} \\
\bottomrule
\end{tabular}
\end{table*}

\begin{table*}[t]
\centering
\caption{View consistency and Gaussian-level metrics on the single objects of VersoBench.
Residual is the adjacent-view residual on the edited object, $\Delta E_{95}$ the 95th percentile of $\Delta E$ inside the edited region over the novel views, and Real res.\ the residual on the object edits of real photographs.
The Gaussian-level metrics compare the Gaussians whose color changes with those of the edited object or part.
The Gaussian-level metrics of VIRGi use the diffuse color of its color network (\cref{sec:supp_baselines}).}
\label{tab:supp_axes}
\small
\setlength{\tabcolsep}{5pt}
\begin{tabular}{lccccccc}
\toprule
 & \multicolumn{3}{c}{View consistency} & \multicolumn{4}{c}{Gaussians} \\
\cmidrule(lr){2-4}\cmidrule(lr){5-8}
Method & Residual$\downarrow$ & $\Delta E_{95}\downarrow$ & Real res.$\downarrow$ & IoU$\uparrow$ & Hidden recall$\uparrow$ & Outside$\downarrow$ & View-dep.$\downarrow$ \\
\midrule
No edit & 2.63 & 27.18 & \phantom{0}9.29 & 0.000 & 0.000 & -- & -- \\
\midrule
EbSynth & 5.23 & 15.10 & 11.61 & -- & -- & -- & -- \\
CHROMA & 4.89 & 27.95 & 11.02 & -- & -- & -- & -- \\
\midrule
Instant Colorization & 3.42 & 18.68 & 13.47 & 0.094 & 0.408 & 0.839 & 0.02 \\
Baek~\etal & 3.53 & 19.92 & 11.57 & 0.384 & 0.263 & 0.509 & 0.04 \\
ICE-G & 5.07 & 19.44 & 11.08 & 0.139 & 0.740 & 0.850 & 0.06 \\
Luo~\etal & 7.37 & 26.89 & 16.40 & 0.001 & 0.000 & 0.887 & 1.00 \\
ReGS & 4.76 & 17.90 & 11.60 & 0.040 & 0.942 & 0.946 & n/a \\
ViP3DE & 7.69 & 34.77 & 16.53 & 0.040 & \textbf{0.948} & 0.956 & n/a \\
Omni-3DEdit & 5.46 & 29.14 & 13.54 & 0.044 & 0.748 & 0.954 & 0.04 \\
VIRGi & 3.12 & 18.35 & \phantom{0}9.12 & 0.089 & 0.343 & 0.871 & n/a \\
\midrule
VersoGS & \textbf{2.37} & \textbf{10.22} & \phantom{0}\textbf{8.35} & \textbf{0.641} & 0.778 & \textbf{0.208} & \textbf{0.00} \\
\bottomrule
\end{tabular}
\end{table*}

\begin{figure}[t]
\centering
\includegraphics[width=\linewidth]{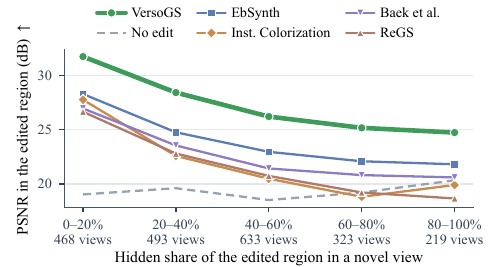}
\caption{PSNR inside the edited region of the novel views of the single-object test edits, grouped as in \cref{fig:hidden_share}.}
\label{fig:supp_psnr}
\end{figure}

\noindent{\textbf{Image Metrics.}}
\Cref{tab:supp_single} lists all image metrics of the single objects.
VersoGS also attains the best SSIM and LPIPS over the full image and inside the edited region.
Over the full image, Baek~\etal comes close because it changes little, and its error on the hidden part stays near that of no edit.
\Cref{fig:supp_psnr} groups the PSNR inside the edited region by the hidden share of each view, as \cref{fig:hidden_share} does for $\Delta E$, and VersoGS attains the highest PSNR at every hidden share.

\noindent{\textbf{Oracle Scope with One Color Map.}}
A segmentation of the scene followed by a color mapping can at best select the Gaussians that the edit concerns.
\Cref{tab:supp_oracle} gives this upper bound on the 70 test edits.
The labeled Gaussians of every edit (\cref{sec:supp_bench}) receive one color map fitted to the edited view, which is an affine map fitted to all visible pixels of these Gaussians or to the changed pixels only, or the color table of \cref{sec:supp_instances}.
All three maps exceed the ten baselines inside the edited region, with 26.28 to 26.46\,dB against 24.26\,dB for EbSynth, so selecting the Gaussians in 3D is what the baselines lack most.
With the same input, VersoGS predicts its own selection and is still 1.4\,dB higher inside the edited region, with a visible error of 4.02 against 7.21 and a hidden error of 8.59 against 9.18, while its full-image PSNR lies within 0.1\,dB of the oracle scope.
One map cannot follow a gradient or two parts that change differently, which the local color maps do.
On the validation split, the \emph{one color map per edit} variant of VersoGS likewise raises the hidden error, from 7.47 to 9.42 (\cref{tab:supp_ablation}).

\begin{table}[t]
\centering
\caption{Oracle scope on the single objects of VersoBench.
The ground-truth Gaussians of the edit receive one color map fitted to the edited view.
The second row fits the affine map to the changed pixels only. All rows read the edit transferred onto the rendering of the scene, except the last, which is the row of \cref{tab:main}.}
\label{tab:supp_oracle}
\footnotesize
\setlength{\tabcolsep}{2.2pt}
\begin{tabular}{lccccc}
\toprule
 & \multicolumn{2}{c}{Edited} & \multicolumn{2}{c}{$\Delta E\downarrow$} & Full \\
\cmidrule(lr){2-3}\cmidrule(lr){4-5}
 & PSNR$\uparrow$ & LPIPS$\downarrow$ & Hidden & Visible & PSNR$\uparrow$ \\
\midrule
No edit & 18.74 & 0.203 & 19.60 & 23.57 & 34.21 \\
\midrule
Oracle scope, affine map & 26.44 & 0.082 & \phantom{0}9.45 & \phantom{0}7.24 & 36.39 \\
\quad fit to changed pixels & 26.46 & 0.081 & \phantom{0}9.52 & \phantom{0}7.21 & 36.36 \\
Oracle scope, color table & 26.28 & 0.085 & \phantom{0}9.18 & \phantom{0}7.30 & \textbf{36.53} \\
\midrule
VersoGS, same input & \textbf{27.89} & \textbf{0.065} & \phantom{0}\textbf{8.59} & \phantom{0}\textbf{4.02} & 36.44 \\
\textcolor{gray}{VersoGS} & \textcolor{gray}{27.97} & \textcolor{gray}{0.065} & \phantom{0}\textcolor{gray}{8.45} & \phantom{0}\textcolor{gray}{3.95} & \textcolor{gray}{36.47} \\
\bottomrule
\end{tabular}
\end{table}

\begin{figure*}[tp]
\centering
\includegraphics[width=\textwidth]{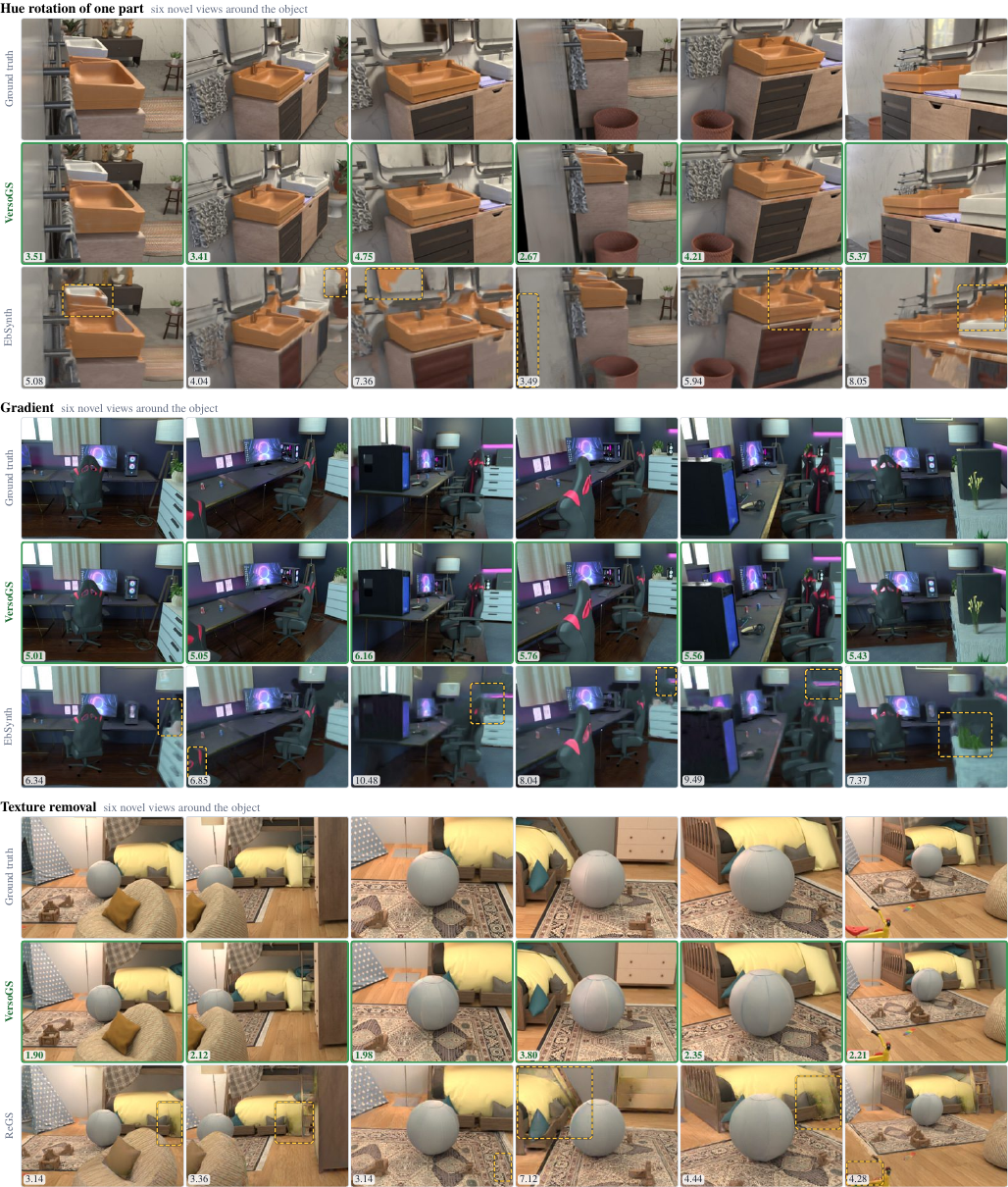}
\caption{Six novel views around the edited object for three single-object edits.
Each group shows the ground truth, VersoGS and the prior method with the lowest error on the edit among those rendered in these views, EbSynth for the first two edits and ReGS for the third.
The numbers give $\Delta E$ inside the edited region of each view, and dashed boxes mark the largest errors (\cref{sec:supp_metrics}).}
\label{fig:supp_orbit}
\end{figure*}

\noindent{\textbf{View Consistency.}}
Along the camera path, VersoGS has the lowest adjacent-view residual, below that of the unedited scene, and the lowest error in its worst views (\cref{tab:supp_axes}).
On the object edits of real photographs, its residual is also the lowest.
An edit that changes the colors of the Gaussians themselves stays consistent across views, whereas the 2D methods and the methods that fit the scene to inconsistent targets change their error from view to view.
\Cref{fig:supp_orbit} follows three edits through six views around the edited object.

\begin{figure*}[tp]
\centering
\includegraphics[width=\textwidth]{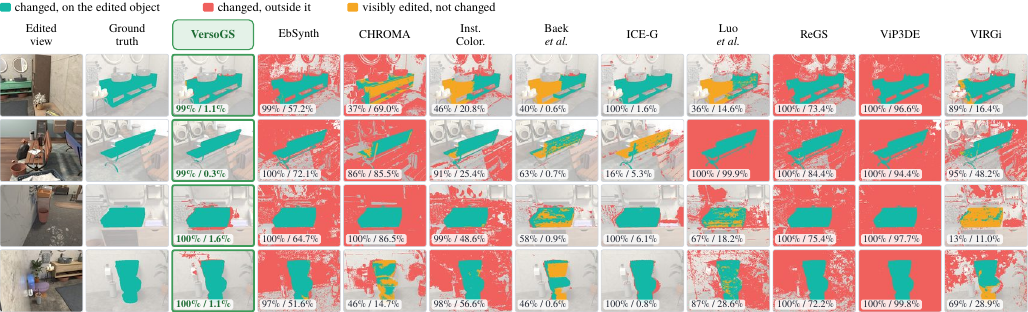}
\caption{Pixels of a novel view that each method changes, for the edits and views of \cref{fig:supp_gauss}.
Teal marks changed pixels of the edited object, red changed pixels outside it, and orange pixels of the object that the ground truth visibly changes and the method does not.
The two numbers give the share of these visibly edited pixels that the method changes and the share of the pixels outside the object that it changes.}
\label{fig:supp_change}
\end{figure*}

\begin{figure*}[tp]
\centering
\includegraphics[width=\textwidth]{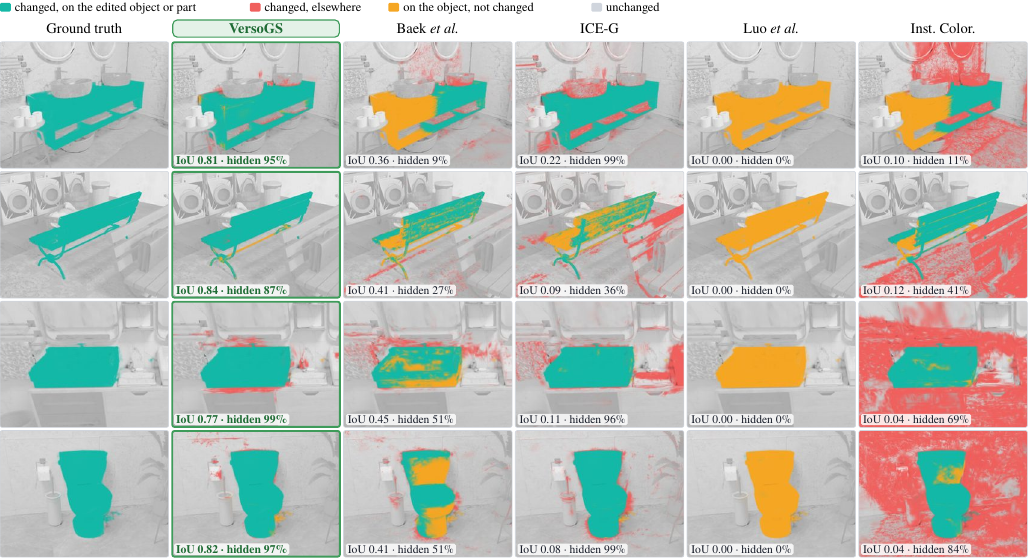}
\caption{Gaussians that each method changes, rendered from the novel views of \cref{fig:supp_change}.
Teal marks changed Gaussians of the edited object or part, red changed Gaussians elsewhere, and orange Gaussians of the object that keep their color.
The numbers give the IoU and the hidden recall, and \cref{tab:supp_axes} lists both for all methods.}
\label{fig:supp_gauss}
\end{figure*}

\begin{figure*}[tp]
\centering
\includegraphics[width=\textwidth]{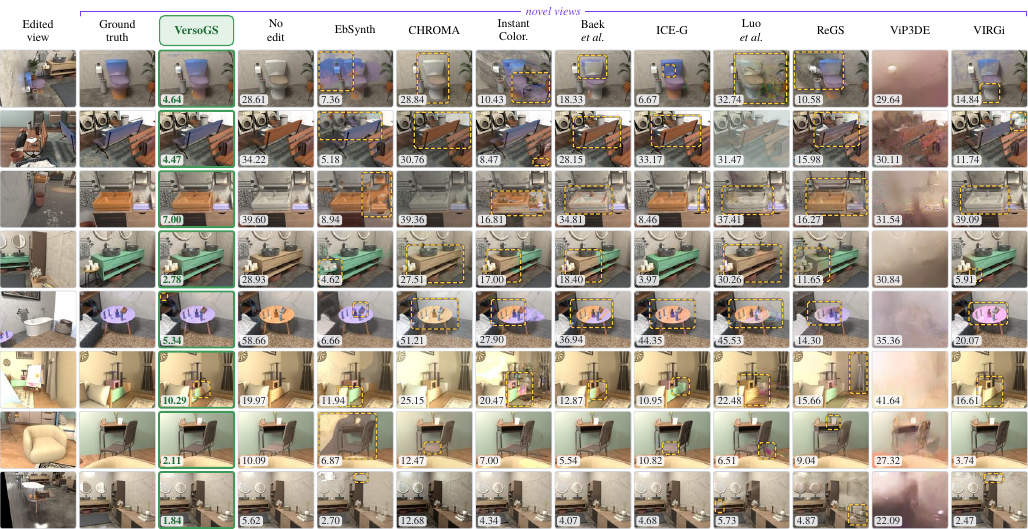}
\caption{Single objects of VersoBench in novel views, with gradients in rows 1 and 2, hue rotations of one part in rows 3 and 4, composites in rows 5 and 6 and texture removals in rows 7 and 8.
The numbers give $\Delta E$ inside the edited region of each view, and dashed boxes mark the largest errors (\cref{sec:supp_metrics}).
Omni-3DEdit appears in \cref{fig:supp_multi,fig:supp_real}.}
\label{fig:supp_single}
\end{figure*}

\noindent{\textbf{Gaussian-Level Metrics.}}
ReGS and ViP3DE change more of the hidden members of the edited object than VersoGS only by changing almost the whole scene, and nearly all of their color change falls outside the object.
Luo~\etal writes its edit entirely into the view-dependent coefficients, so the view-independent color of the scene does not change and the edit holds only near the views that it fits.
VersoGS writes the edit into the view-independent color alone.
\Cref{fig:supp_change} shows which pixels of a novel view each method changes, and \cref{fig:supp_gauss} shows the changed Gaussians in the same views.
In both figures, Baek~\etal, Luo~\etal and Instant Colorization miss much of the hidden side of the object, the 2D methods and most fitting methods change surfaces far from the object, and VersoGS covers the edited object with few changes elsewhere.
\Cref{fig:supp_single} compares all methods on two single-object edits of each type.

\subsection{Identical Objects and Sequential Edits}
\label{sec:supp_twins}

\begin{table}[t]
\centering
\caption{Eight pairs of identical objects in the validation scenes.
In Both, one edited view gives different targets to the two objects A and B.
In One, only A is edited, and Kept is the change of B.
In Sequential, B is edited after A.}
\label{tab:supp_twins}
\footnotesize
\setlength{\tabcolsep}{2.1pt}
\begin{tabular}{lccccccc}
\toprule
 & \multicolumn{3}{c}{Both} & \multicolumn{2}{c}{One} & \multicolumn{2}{c}{Sequential} \\
\cmidrule(lr){2-4}\cmidrule(lr){5-6}\cmidrule(lr){7-8}
 & A & B & Wrong & A & Kept & A & B \\
Method & $\Delta E\downarrow$ & $\Delta E\downarrow$ & (\%)$\downarrow$ & $\Delta E\downarrow$ & $\Delta E\downarrow$ & $\Delta E\downarrow$ & $\Delta E\downarrow$ \\
\midrule
No edit & 18.79 & 20.60 & 15.8 & 18.71 & \phantom{0}0.00 & -- & -- \\
\midrule
EbSynth & \phantom{0}8.29 & \phantom{0}8.25 & \phantom{0}8.8 & \phantom{0}8.42 & \phantom{0}5.53 & -- & -- \\
CHROMA & 21.21 & 20.77 & 16.4 & 21.48 & \phantom{0}8.15 & -- & -- \\
\midrule
Inst.\ Colorization & \phantom{0}8.68 & \phantom{0}9.05 & \phantom{0}4.8 & \phantom{0}8.67 & \phantom{0}5.62 & \phantom{0}9.49 & 10.58 \\
Baek~\etal & 11.25 & 12.30 & \phantom{0}9.0 & 10.06 & \phantom{0}\textbf{0.49} & 10.21 & 11.39 \\
ICE-G & 13.82 & 11.14 & \phantom{0}9.2 & 13.49 & \phantom{0}2.53 & 13.54 & 11.29 \\
Luo~\etal & 13.16 & 13.57 & \phantom{0}9.4 & 13.33 & \phantom{0}2.98 & 13.66 & 13.79 \\
ReGS & 10.92 & 10.91 & \phantom{0}9.2 & 11.09 & \phantom{0}7.17 & 10.94 & 11.14 \\
ViP3DE & 23.48 & 19.91 & 10.2 & 23.19 & 15.11 & 27.79 & 25.08 \\
Omni-3DEdit & 16.86 & 15.96 & 14.7 & 16.81 & \phantom{0}6.18 & 20.43 & 19.77 \\
VIRGi & 16.92 & 16.12 & 16.2 & 16.73 & \phantom{0}5.95 & -- & -- \\
\midrule
VersoGS & \phantom{0}\textbf{7.36} & \phantom{0}\textbf{7.37} & \phantom{0}\textbf{2.4} &\phantom{0}\textbf{5.48} & \phantom{0}0.63 & \phantom{0}\textbf{5.52} & \phantom{0}\textbf{7.23} \\
\bottomrule
\end{tabular}
\end{table}

An edit has to stay on the object that it targets even when an identical object stands next to it.
When one edited view gives different targets to two identical objects, VersoGS assigns the wrong target to the fewest pixels and has the lowest error on both objects (\cref{tab:supp_twins}).
When only the first object is edited, the second object changes least under Baek~\etal, which also edits the first object much less accurately, and VersoGS keeps the change of the second object below one unit of $\Delta E$ while editing the first object most accurately.
Applied twice in sequence, VersoGS edits the second object on the scene that the first edit produced, and its errors on both objects stay below those of all methods that can edit a scene twice.
The 2D methods produce no scene for a second edit, and VIRGi is run on single edits.
The kernel embedding keeps the two objects apart through its position and semantic terms, and a single color map for the whole edit more than triples the wrong-target rate (\cref{sec:supp_abl_hidden}).

\subsection{Repeated Objects}
\label{sec:supp_multi}

\begin{table*}[t]
\centering
\caption{All metrics on the repeated objects of VersoBench, with 34 propagation and 15 control edits in five test scenes.
Hidden and Visible denote the parts of the edited region that the edited view does not show and shows, Edited the edited region, and Full the whole image.}
\label{tab:supp_multi}
\small
\setlength{\tabcolsep}{3.6pt}
\begin{tabular}{lccccccccc}
\toprule
 & \multicolumn{6}{c}{Propagation} & \multicolumn{3}{c}{Control} \\
\cmidrule(lr){2-7}\cmidrule(lr){8-10}
 & Hidden & Visible & \multicolumn{2}{c}{Edited} & Full & Changed & Hidden & Edited & Changed \\
\cmidrule(lr){4-5}
Method & $\Delta E\downarrow$ & $\Delta E\downarrow$ & PSNR$\uparrow$ & LPIPS$\downarrow$ & PSNR$\uparrow$ & bg.\,(\%)$\downarrow$ & $\Delta E\downarrow$ & PSNR$\uparrow$ & bg.\,(\%)$\downarrow$ \\
\midrule
No edit & 27.58 & 30.14 & 18.48 & 0.250 & 31.03 & \phantom{0}0.0 & 16.13 & 21.90 & \phantom{0}0.0 \\
\midrule
EbSynth & \textbf{11.18} & \phantom{0}6.74 & 24.54 & 0.227 & 20.75 & 70.1 & \phantom{0}9.31 & 26.31 & 66.6 \\
CHROMA & 23.92 & 25.32 & 19.01 & 0.220 & 22.08 & 88.0 & 18.24 & 19.17 & 87.8 \\
\midrule
Instant Colorization & 25.34 & \phantom{0}5.13 & 20.38 & 0.200 & 25.38 & 12.5 & 14.22 & 23.71 & 20.3 \\
Baek~\etal & 26.77 & 10.55 & 20.82 & 0.193 & 32.41 & \phantom{0}\textbf{0.1} & 14.36 & 27.61 & \phantom{0}\textbf{0.3} \\
ICE-G & 11.50 & \phantom{0}9.12 & 25.43 & 0.105 & 31.43 & 13.1 & 11.29 & 25.56 & 11.6 \\
Luo~\etal & 27.10 & 17.80 & 19.66 & 0.246 & 27.05 & 11.2 & 15.24 & 22.88 & 15.4 \\
ReGS & 17.55 & \phantom{0}8.17 & 20.76 & 0.197 & 20.07 & 80.4 & 14.85 & 22.13 & 81.1 \\
ViP3DE & 28.77 & 27.36 & 15.01 & 0.635 & 15.34 & 97.0 & 22.67 & 15.85 & 97.5 \\
Omni-3DEdit & 27.84 & 24.89 & 16.41 & 0.290 & 21.58 & 72.8 & 19.70 & 18.41 & 73.7 \\
VIRGi & 12.47 & \phantom{0}6.49 & 25.62 & 0.114 & 22.11 & 33.2 & \phantom{0}8.57 & 28.04 & 28.0 \\
\midrule
VersoGS, instance propagation off & 16.92 & \phantom{0}2.74 & 25.74 & 0.117 & 35.66 & \phantom{0}1.1 & \phantom{0}\textbf{5.43} & \textbf{35.94} & \phantom{0}0.5 \\
VersoGS & 11.40 & \phantom{0}\textbf{2.65} & \textbf{28.73} & \textbf{0.079} & \textbf{37.82} & \phantom{0}2.0 & \phantom{0}\textbf{5.43} & \textbf{35.94} & \phantom{0}0.5 \\
\bottomrule
\end{tabular}
\end{table*}

\begin{table}[t]
\centering
\caption{Small repeated objects with at least three copies, with 20 propagation edits in four test scenes and the columns of \cref{tab:supp_multi}.}
\label{tab:supp_small}
\footnotesize
\setlength{\tabcolsep}{2.4pt}
\begin{tabular}{lccccc}
\toprule
 & Hidden & Visible & Edited & Full & Changed \\
Method & $\Delta E\downarrow$ & $\Delta E\downarrow$ & PSNR$\uparrow$ & PSNR$\uparrow$ & bg.\,(\%)$\downarrow$ \\
\midrule
No edit & 25.01 & 35.62 & 17.57 & 41.57 & \phantom{0}0.0 \\
\midrule
EbSynth & 13.97 & 14.56 & 23.24 & 21.81 & 68.8 \\
CHROMA & 25.71 & 34.52 & 16.41 & 20.83 & 89.2 \\
\midrule
Inst.\ Colorization & 14.08 & \phantom{0}7.57 & 22.86 & 23.40 & 18.8 \\
Baek~\etal & 21.05 & 17.53 & 21.65 & 43.92 & \phantom{0}\textbf{0.2} \\
ICE-G & 15.21 & 16.82 & 22.95 & 37.28 & \phantom{0}7.8 \\
Luo~\etal & 25.30 & 25.28 & 19.14 & 26.42 & 21.4 \\
ReGS & 15.77 & 12.33 & 21.62 & 20.29 & 81.4 \\
ViP3DE & 27.06 & 30.67 & 15.33 & 15.88 & 97.5 \\
Omni-3DEdit & 25.85 & 31.56 & 16.42 & 21.87 & 72.1 \\
VIRGi & 16.45 & 20.46 & 22.49 & 22.77 & 29.6 \\
\midrule
VersoGS, inst.\ prop.\ off & \phantom{0}7.40 & \phantom{0}\textbf{3.24} & 31.98 & 48.65 & \phantom{0}0.5 \\
VersoGS & \phantom{0}\textbf{6.62} & \phantom{0}3.26 & \textbf{32.36} & \textbf{48.67} & \phantom{0}0.7 \\
\bottomrule
\end{tabular}
\end{table}

\noindent{\textbf{Extended Edits.}}
\Cref{tab:supp_multi} lists all metrics of the repeated objects.
The instance propagation extends 20 of the 34 propagation edits, lowers the hidden error in every extended edit, and extends none of the 15 control edits.
Over all propagation edits, it raises the share of the hidden Gaussians of the copies that change from 0.48 to 0.77, and 77\% of the Gaussians that VersoGS changes belong to the copies, against 91\% without it.
The full-image PSNR of these edits rises from 35.66 to 37.82\,dB.

\noindent{\textbf{Small Repeated Objects.}}
On the 20 edits of small repeated objects (\cref{tab:supp_small}), VersoGS has the lowest hidden error with the instance propagation on or off, and switched on, it extends 5 edits.

\begin{figure*}[tp]
\centering
\includegraphics[width=\textwidth]{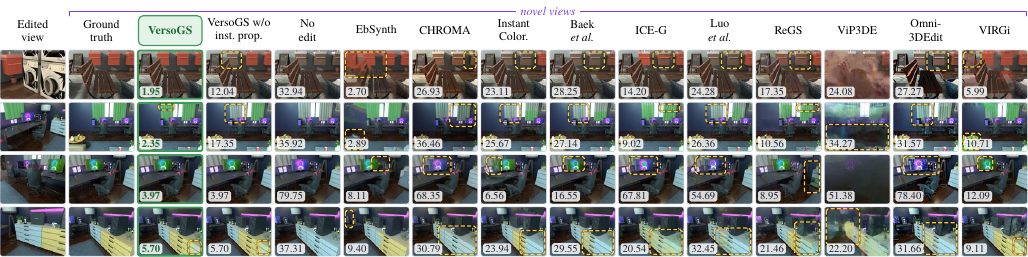}
\caption{Repeated objects of VersoBench in novel views.
Rows 1 and 2 show propagation edits, in which the hidden copies follow, and rows 3 and 4 control edits, in which the user kept a visible copy unchanged.
The numbers give $\Delta E$ inside the edited region of each view, and dashed boxes mark the largest errors (\cref{sec:supp_metrics}).}
\label{fig:supp_multi}
\end{figure*}

\noindent{\textbf{Model Selection.}}
The instance propagation was fixed on the validation scenes before it was run on the test scenes.
On the 16 propagation and 4 control edits of the validation scenes, it extends 4 propagation edits and no control edit (\cref{tab:supp_abl_inst}).
\Cref{fig:supp_multi} compares all methods on two propagation edits and two control edits.

\subsection{Real Captures and NeRF Synthetic}
\label{sec:supp_real}

\begin{table*}[t]
\centering
\caption{All metrics on the real captures, averaged over seven Mip-NeRF 360 scenes.
Every method receives the edit transferred onto the rendering of the scene, and the last row gives VersoGS with the edited photograph itself as its input on the object edits.}
\label{tab:supp_real}
\small
\setlength{\tabcolsep}{3.1pt}
\begin{tabular}{lcccccccccccc}
\toprule
 & \multicolumn{6}{c}{Human edits of IReNe} & \multicolumn{6}{c}{Object edits of real photographs} \\
\cmidrule(lr){2-7}\cmidrule(lr){8-13}
 & \multicolumn{3}{c}{Full} & \multicolumn{3}{c}{Edited} & \multicolumn{3}{c}{Full} & \multicolumn{3}{c}{Edited} \\
\cmidrule(lr){2-4}\cmidrule(lr){5-7}\cmidrule(lr){8-10}\cmidrule(lr){11-13}
Method & PSNR$\uparrow$ & SSIM$\uparrow$ & LPIPS$\downarrow$ & PSNR$\uparrow$ & SSIM$\uparrow$ & LPIPS$\downarrow$ & PSNR$\uparrow$ & SSIM$\uparrow$ & LPIPS$\downarrow$ & PSNR$\uparrow$ & SSIM$\uparrow$ & LPIPS$\downarrow$ \\
\midrule
No edit & 23.15 & 0.858 & 0.206 & 19.73 & 0.809 & 0.269 & 28.81 & 0.959 & 0.080 & 16.95 & 0.734 & 0.380 \\
\midrule
EbSynth & 23.73 & 0.698 & 0.341 & 22.54 & 0.648 & 0.344 & 22.04 & 0.735 & 0.350 & 21.64 & 0.751 & 0.333 \\
CHROMA & 21.89 & 0.815 & 0.202 & 20.35 & 0.781 & 0.239 & 22.11 & 0.899 & 0.117 & 17.31 & 0.762 & 0.346 \\
\midrule
Instant Colorization & 20.53 & 0.716 & 0.292 & 19.26 & 0.663 & 0.312 & 23.43 & 0.844 & 0.158 & 17.59 & 0.575 & 0.339 \\
Baek~\etal & 24.06 & 0.857 & 0.201 & 21.18 & 0.807 & 0.246 & 28.67 & 0.956 & 0.069 & 18.62 & 0.716 & 0.330 \\
ICE-G & 24.56 & 0.849 & 0.202 & 22.14 & 0.804 & 0.233 & 29.40 & 0.956 & 0.072 & 21.53 & 0.805 & 0.245 \\
Luo~\etal & 20.68 & 0.733 & 0.318 & 18.78 & 0.664 & 0.368 & 23.69 & 0.865 & 0.171 & 16.95 & 0.590 & 0.444 \\
ReGS & 19.68 & 0.624 & 0.297 & 18.85 & 0.580 & 0.290 & 20.59 & 0.688 & 0.254 & 20.05 & 0.651 & 0.274 \\
ViP3DE & 14.47 & 0.378 & 0.691 & 13.75 & 0.279 & 0.708 & 15.60 & 0.468 & 0.638 & 16.16 & 0.432 & 0.658 \\
Omni-3DEdit & 19.14 & 0.554 & 0.361 & 17.24 & 0.506 & 0.390 & 19.61 & 0.633 & 0.269 & 15.61 & 0.513 & 0.407 \\
VIRGi & 23.08 & 0.745 & 0.220 & 22.48 & 0.725 & 0.209 & 21.85 & 0.768 & 0.210 & 22.37 & 0.774 & 0.229 \\
\midrule
VersoGS & \textbf{25.64} & \textbf{0.865} & \textbf{0.178} & \textbf{23.39} & \textbf{0.836} & \textbf{0.194} & \textbf{31.78} & \textbf{0.971} & \textbf{0.053} & \textbf{22.51} & \textbf{0.827} & \textbf{0.217} \\
VersoGS, photograph & -- & -- & -- & -- & -- & -- & 32.12 & 0.972 & 0.051 & 23.03 & 0.839 & 0.205 \\
\bottomrule
\end{tabular}
\end{table*}

\begin{table}[t]
\centering
\caption{NeRF Synthetic recoloring set of IReNe~\cite{mazzucchelli2024irene}, with five scenes, one recolored input view and 200 test views per scene, scored over the full image.
VIRGi trains its own representation on the 100 training images.
$^\ast$\,geometry that the black input background hides and the white evaluation background reveals.}
\label{tab:supp_nerfsyn}
\footnotesize
\setlength{\tabcolsep}{6pt}
\begin{tabular}{lccc}
\toprule
Method & PSNR$\uparrow$ & SSIM$\uparrow$ & LPIPS$\downarrow$ \\
\midrule
No edit & 22.78 & 0.955 & 0.075 \\
\midrule
EbSynth & 27.20 & 0.940 & 0.080 \\
CHROMA & 24.26 & 0.954 & 0.063 \\
\midrule
Instant Colorization & 23.71 & 0.917 & 0.075 \\
Baek~\etal & 26.36 & 0.953 & 0.061 \\
ICE-G & 26.22 & 0.948 & 0.061 \\
Luo~\etal{}$^\ast$ & 16.63 & 0.785 & 0.287 \\
ReGS & 25.02 & 0.921 & 0.072 \\
ViP3DE$^\ast$ & 13.76 & 0.775 & 0.243 \\
Omni-3DEdit$^\ast$ & \phantom{0}1.38 & 0.120 & 0.433 \\
VIRGi & 30.97 & 0.968 & 0.039 \\
\midrule
VersoGS & \textbf{31.18} & \textbf{0.971} & \textbf{0.033} \\
\bottomrule
\end{tabular}
\end{table}

\begin{figure*}[tp]
\centering
\includegraphics[width=\textwidth]{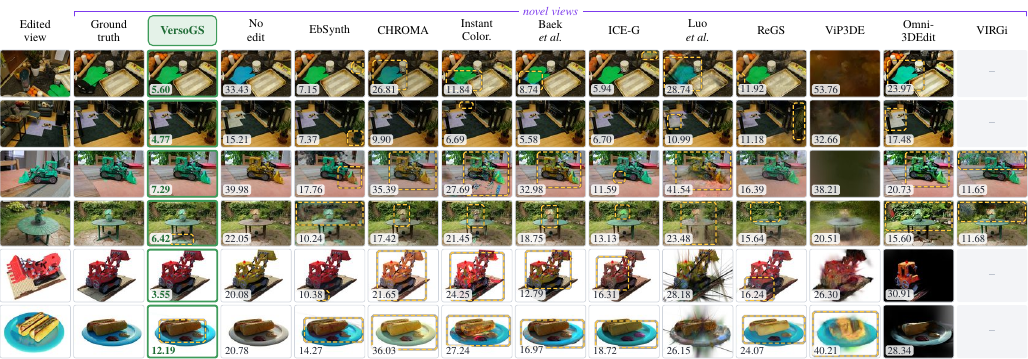}
\caption{Real captures and NeRF Synthetic in novel views, with human edits of IReNe in test photographs in rows 1 and 2, hue rotations of one object in real photographs in rows 3 and 4, and NeRF Synthetic recolorings of IReNe in test views in rows 5 and 6.
The numbers give $\Delta E$ inside the edited region of each view and, on NeRF Synthetic, over the object, and dashed boxes mark the largest errors (\cref{sec:supp_metrics}).
The VIRGi column shows the object edits only.}
\label{fig:supp_real}
\end{figure*}

\noindent{\textbf{Human Edits and Object Edits.}}
\Cref{tab:main} lists the PSNR inside the edited region for both sets.
On the human edits of IReNe, VersoGS attains the best full-image and edited-region scores (\cref{tab:supp_real}).
On the object edits of real photographs, VersoGS leads on all six metrics.
VIRGi, the strongest prior method inside the edited region on the object edits, comes within 0.14\,dB of VersoGS there, but it fits each of the seven real scenes for 38\,min on average before the first edit (\cref{sec:supp_timing}), and its full-image PSNR is 9.9\,dB lower because its images come from its own representation.
\Cref{fig:supp_real} shows two human edits of IReNe, two object edits and two NeRF Synthetic recolorings.

\noindent{\textbf{NeRF Synthetic.}}
VersoGS attains the best PSNR, SSIM and LPIPS (\cref{tab:supp_nerfsyn}).
VIRGi, trained as in its paper, comes second, with a PSNR difference of $-0.21$\,dB and a 95\% interval of $[-0.79,0.49]$, a slightly lower SSIM and a higher LPIPS.
The methods marked with $^\ast$ produce opaque geometry or recolored Gaussians that the black input background hides and the white evaluation background reveals (rows 5 and 6 of \cref{fig:supp_real}).
\Cref{tab:main} lists the same PSNR values, including the 1.38\,dB of Omni-3DEdit, one of the marked methods.

\section{Ablation Study}
\label{sec:supp_ablation}

\begin{table*}[t]
\centering
\caption{All ablations on the validation split, grouped as in \cref{tab:ablation} with the other design choices last.
Edited is the PSNR inside the edited region, Single and Pairs the changed background on the single objects and around the pairs of identical objects, and Wrong the wrong-target rate.
Runs 1 and 2 start from the random seeds of VersoGS and of its second training run.
The gray rows give this second run and the range over three additional retrainings of the color stage with the edit scope fixed, computed before rounding.}
\label{tab:supp_ablation}
\small
\setlength{\tabcolsep}{6pt}
\begin{tabular}{lcccccc}
\toprule
 & Edited & \multicolumn{2}{c}{$\Delta E\downarrow$} & \multicolumn{2}{c}{Changed bg.\,(\%)$\downarrow$} & Wrong \\
\cmidrule(lr){3-4}\cmidrule(lr){5-6}
 & PSNR$\uparrow$ & Visible & Hidden & Single & Pairs & (\%)$\downarrow$ \\
\midrule
VersoGS & 27.62 & 5.02 & \phantom{0}7.47 & 0.85 & 0.41 & 2.4 \\
\textcolor{gray}{second training run} & \textcolor{gray}{27.27} & \textcolor{gray}{5.21} & \phantom{0}\textcolor{gray}{7.98} & \textcolor{gray}{0.85} & \textcolor{gray}{0.38} & \textcolor{gray}{2.2} \\
\textcolor{gray}{color stage retraining range} & \phantom{0}\textcolor{gray}{0.11} & \textcolor{gray}{0.05} & \phantom{0}\textcolor{gray}{0.16} & \textcolor{gray}{0.05} & \textcolor{gray}{0.02} & \textcolor{gray}{0.2} \\
\midrule
\multicolumn{7}{l}{\textit{Boundary of the Edit}} \\
\quad changed pixels only, run 1 & 27.32 & 5.07 & \phantom{0}8.06 & 0.80 & 0.43 & 2.6 \\
\quad changed pixels only, run 2 & 27.35 & 5.17 & \phantom{0}8.26 & 0.99 & 0.36 & 2.4 \\
\quad w/o discriminant evidence & 27.14 & 5.42 & \phantom{0}7.79 & 0.71 & 0.32 & 2.1 \\
\quad w/o contact weighting, run 2 & 27.36 & 5.13 & \phantom{0}7.93 & 0.94 & 0.43 & 2.3 \\
\quad w/o support & 27.65 & 5.02 & \phantom{0}7.46 & 1.21 & 0.50 & 2.4 \\
\quad w/o gate & 28.05 & 4.87 & \phantom{0}7.13 & 1.06 & 0.52 & 2.5 \\
\multicolumn{7}{l}{\textit{Hidden Side of the Edited Object}} \\
\quad visible Gaussians only & 24.06 & 6.80 & 14.61 & 0.41 & 0.14 & 5.7 \\
\quad averaged key color change & 26.86 & 6.14 & \phantom{0}8.56 & 0.72 & 0.40 & 3.9 \\
\quad one color map per edit & 26.40 & 5.64 & \phantom{0}9.42 & 0.94 & 0.42 & 8.1 \\
\quad single-pixel depth buffer & 27.57 & 4.96 & \phantom{0}7.63 & 0.86 & 0.37 & 2.7 \\
\quad predicted visibility & 27.29 & 5.16 & \phantom{0}8.10 & 0.89 & 0.42 & 2.8 \\
\quad soft write-back & 27.47 & 5.20 & \phantom{0}7.75 & 0.91 & 0.45 & 2.2 \\
\multicolumn{7}{l}{\textit{Other Design Choices}} \\
\quad w/o seed readout, run 1 & 27.38 & 5.31 & \phantom{0}7.67 & 0.80 & 0.41 & 2.6 \\
\quad w/o seed readout, run 2 & 27.43 & 5.30 & \phantom{0}7.72 & 0.78 & 0.48 & 2.2 \\
\quad w/o camera coordinates, run 1 & 27.48 & 5.02 & \phantom{0}7.51 & 0.76 & 0.28 & 2.2 \\
\quad w/o camera coordinates, run 2 & 27.59 & 5.00 & \phantom{0}7.36 & 0.92 & 0.35 & 2.1 \\
\quad w/o FiLM, run 1 & 27.43 & 5.07 & \phantom{0}7.79 & 0.90 & 0.30 & 2.3 \\
\quad w/o FiLM, run 2 & 27.34 & 5.18 & \phantom{0}7.71 & 0.87 & 0.32 & 2.5 \\
\quad gate statistics of the local head & 27.62 & 5.02 & \phantom{0}7.47 & 0.85 & 0.41 & 2.4 \\
\quad local color map in training & 27.61 & 4.99 & \phantom{0}7.40 & 0.88 & 0.41 & 2.3 \\
\quad w/o synthetic edits & 26.41 & 6.42 & \phantom{0}8.57 & 0.65 & 0.20 & 2.3 \\
\quad w/o gate and Blender edits & 27.86 & 4.95 & \phantom{0}7.48 & 1.09 & 0.51 & 2.6 \\
\bottomrule
\end{tabular}
\end{table*}

\begin{figure}[t]
\centering
\includegraphics[width=\linewidth]{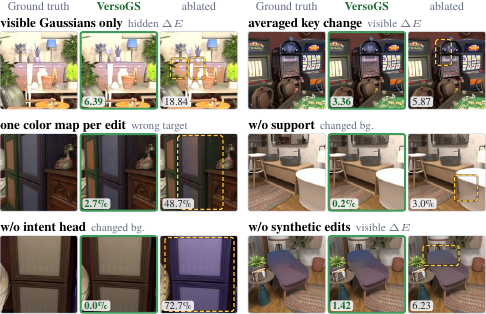}
\caption{Ablation examples on the validation split.
Each group shows the ground truth, VersoGS and the ablated model in one novel view, with a control edit for the intent head.
The numbers give the metric named beside each ablation in the shown view, and dashed boxes mark the largest departures from VersoGS.}
\label{fig:supp_abl_examples}
\end{figure}

\Cref{tab:supp_ablation} changes every part of VersoGS on its own on the validation split, with its 32 edits and eight pairs of identical objects, and \cref{tab:ablation} shows its main rows.
The \emph{changed pixels only} variant and the variants without discriminant evidence, contact weighting, seed readout, camera coordinates or FiLM retrain both stages, and the last three variants retrain the color stage from the same edit scope and random seed.
All other rows keep the weights of the final model and the same encoder pass and change one part at inference, so their differences carry no training noise.
Two further retrained variants, without identity evidence and without semantic features, are compared by the IoU of their selection in \cref{sec:supp_abl_boundary}.
The last group of \cref{tab:ablation} draws on three tables.
Its Single column is from \cref{tab:supp_ablation}, its Groups and Hue columns are the first runs of \cref{tab:supp_groups}, and its Copies column is the One copy column of \cref{tab:supp_abl_inst_test}, where the \emph{changed pixels only} entry is the \emph{intent w/o unchanged share} row.
\Cref{fig:supp_abl_examples} shows one example for six changes.

\noindent{\textbf{Color Stage Retraining.}}
Three additional training runs use different random seeds for the color stage while keeping the edit scope fixed.
Their visible error ranges from 5.00 to 5.05 and their hidden error from 7.37 to 7.52.
The \emph{color stage retraining range} row summarizes this variation.

\noindent{\textbf{Retraining Both Stages.}}
The \emph{second training run} first retrains the edit scope and then retrains the color stage with that scope frozen.
This run changes color accuracy more than retraining the color stage alone, so the edit-scope ablations are compared with both full-model runs.

\subsection{Boundary of the Edit}
\label{sec:supp_abl_boundary}

\noindent{\textbf{Changed Pixels Only.}}
The \emph{changed pixels only} variant keeps the positive seeds as the only examples.
It sets the image features of every candidate under an unchanged pixel to zero, pools the edit vector over the changed patches, removes the negative seeds from the seed readout, the semantic evidence, the identity evidence and the support, and retrains both stages.
On the validation split, its two runs change 0.80\% and 0.99\% of the background around single objects, against 0.85\% in both runs of VersoGS, and their hidden error is slightly higher (\cref{tab:supp_ablation}).
On the three large human edits of IReNe, which change about 90\% of the view, its two runs change 29.8\% and 43.9\% of the background, against 2.3\% and 2.7\% for VersoGS.
With its selection threshold raised until it removes as much of the color difference to the edited photographs as VersoGS, it still changes 17.6\% and 7.3\% of the background.
On each of the three edits, the two runs of VersoGS differ by at most 2.3 points of changed background, and the two runs of the variant by 7 to 20 points.
\Cref{sec:supp_abl_groups} compares the variant with VersoGS on edits that go beyond one object.

\noindent{\textbf{Discriminant Evidence.}}
The \emph{w/o discriminant evidence} variant removes the semantic projection separating positive and negative seeds and retrains both stages, raising visible error above both full-model runs while its hidden error stays between them.
Less of the background changes without it, so on the validation split the evidence trades a slightly larger changed background for accuracy on the visible side.
No validation edit changes more than 17\% of the edited view, whereas the evidence matters on the three large human edits of IReNe, which cover most of the view, so few negative seeds remain and the changed background grows from 2.3\% to 19.7\% without it.

\noindent{\textbf{Identity Evidence and Contact Weighting.}}
With the identity evidence, the Gaussians that two training runs select overlap whole edited objects with an IoU of 0.70 and 0.70, against 0.69 and 0.67 for two runs without it.
Setting its gain $\beta$ to zero at inference lowers the IoU of the same two models to 0.67 and 0.66, below the models trained without it, so the edit scope relies on the evidence at the boundaries of objects.
The \emph{w/o contact weighting} variant removes the extra scope-loss weight on candidates in contact zones, increasing selections outside the edited objects in both runs.
When one of two identical objects is edited, the Gaussians selected outside it amount to 0.66 and 0.52 of its size, against 0.82 and 0.58 without the weighting, and when both receive different edits, the share outside the two objects falls to 0.51 and 0.52, against 0.59 and 0.61.
Elsewhere, whole-object overlap changes little, with IoUs of 0.70 and 0.70 against 0.70 and 0.69.

\noindent{\textbf{Semantic Features.}}
Retraining both stages without the semantic features of the scene encoder lowers the IoU of the selected Gaussians with whole edited objects from 0.70 to 0.60, measured with the single-pixel depth buffer, showing that these features improve object selection.

\noindent{\textbf{Support.}}
The \emph{w/o support} variant skips the kernel comparison between keys and negative seeds for hidden Gaussians.
Color errors barely change, but more background is recolored around single objects and pairs of identical objects.
The \emph{changed pixels only} variant also runs without the support, but it is retrained, so its edit scope differs from that of VersoGS and its rows are not comparable with this row.

\noindent{\textbf{Gate.}}
The \emph{w/o gate} variant sets $\pi_i=1$, slightly reducing color errors while increasing changed background on single objects and around identical-object pairs.

\subsection{Hidden Side of the Edited Object}
\label{sec:supp_abl_hidden}

\noindent{\textbf{Hidden Gaussians.}}
The \emph{visible Gaussians only} variant keeps hidden Gaussians at their original colors, increasing hidden error and lowering accuracy inside the edited region.
Less of the background changes, because nothing spreads beyond what the edited view shows.

\noindent{\textbf{Local Color Map and Kernel.}}
The \emph{averaged key color change} variant replaces the local color map with a kernel-weighted average of the observed color changes at the keys, increasing errors on both sides and the wrong-target rate.
This transfers observed pixel changes instead of fitting a color map and applying it to each Gaussian's own color.
The \emph{one color map per edit} variant fits a shared map to all keys, allowing one object's observations to influence another and increasing hidden error and the wrong-target rate.

\noindent{\textbf{Depth Buffer.}}
The \emph{single-pixel depth buffer} variant replaces the $5\times5$ buffer of opaque centers with a single-pixel buffer of all centers, changing hidden error by an amount comparable to retraining and slightly increasing the wrong-target rate.
The buffer is meant for real captures, where the single-pixel buffer marks surfaces behind the object as visible (\cref{sec:supp_inputs}).

\noindent{\textbf{Visibility and Write-Back.}}
The \emph{predicted visibility} variant replaces the depth-buffer test with the auxiliary visibility head, while \emph{soft write-back} scales the update by the scope probability instead of using a binary selection.
Both changes increase hidden error.

\subsection{Copies of the Edited Object}
\label{sec:supp_abl_inst}

\begin{table}[!t]
\centering
\caption{Instance propagation on the validation scenes, with 16 propagation and 4 control edits in two scenes.
Ext.\ is the number of extended edits, Copy the share of the added Gaussians that belong to a copy, and Changed bg.\ the share of the pixels outside the edited region that change.}
\label{tab:supp_abl_inst}
\footnotesize
\setlength{\tabcolsep}{2.0pt}
\begin{tabular}{lcccccc}
\toprule
 & \multicolumn{4}{c}{Propagation} & \multicolumn{2}{c}{Control} \\
\cmidrule(lr){2-5}\cmidrule(lr){6-7}
 & & Hidden & Changed & Copy & & Changed \\
 & Ext. & $\Delta E\downarrow$ & bg.\,(\%)$\downarrow$ & (\%)$\uparrow$ & Ext. & bg.\,(\%)$\downarrow$ \\
\midrule
instance propagation off & 0 & 19.02 & 0.09 & -- & 0 & \phantom{0}0.05 \\
w/o intent head & 16 & 12.08 & 8.50 & 18 & 4 & 28.21 \\
intent w/o region statistics & 5 & 16.38 & 0.79 & 58 & 0 & \phantom{0}0.05 \\
intent with several pieces & 3 & 17.16 & 0.52 & 51 & 0 & \phantom{0}0.05 \\
\midrule
VersoGS & 4 & 16.32 & 0.54 & 65 & 0 & \phantom{0}0.05 \\
\bottomrule
\end{tabular}
\end{table}

With the \emph{instance propagation off}, VersoGS stops after the edit scope and color transfer, so hidden copies outside the selected object cannot follow the edit.
The \emph{w/o intent head} variant extends every edit using the voxel match alone, reducing hidden error while recoloring background and extending control edits.
VersoGS uses the intent head to reject control edits and keeps a larger share of the added Gaussians on the copies.
The \emph{intent w/o region statistics} variant removes $\mathbf{d}$ from the intent head, extending edits more readily but reducing copy purity and increasing changed background.
The \emph{intent with several pieces} variant requires the exemplar to contain several connected pieces before propagation, extending fewer edits with higher hidden error.
The VersoGS rows in \cref{tab:supp_multi} isolate instance propagation, which lowers hidden error in all 20 extended test edits.

\begin{table}[!t]
\centering
\caption{Instance propagation on the test set, with 34 propagation and 15 control edits.
One copy and Several count the extended edits among the 26 propagation edits whose edited view shows one changed copy and among the 8 whose view shows several, and Ext.\ counts the extended control edits.
\emph{Intent w/o unchanged share} is retrained with the recipe of VersoGS.}
\label{tab:supp_abl_inst_test}
\footnotesize
\setlength{\tabcolsep}{1.5pt}
\begin{tabular}{lccccc}
\toprule
 & \multicolumn{3}{c}{Propagation} & \multicolumn{2}{c}{Control} \\
\cmidrule(lr){2-4}\cmidrule(lr){5-6}
 & One copy & Several & Hidden & Ext. & Changed \\
 & (of 26) & (of 8) & $\Delta E\downarrow$ & (of 15) & bg.\,(\%)$\downarrow$ \\
\midrule
instance propagation off & \phantom{0}0 & 0 & 16.92 & \phantom{0}0 & 0.5 \\
w/o intent head & 26 & 8 & \phantom{0}7.10 & 15 & 9.4 \\
intent w/o unchanged share & \phantom{0}2 & 6 & 15.66 & \phantom{0}1 & 1.1 \\
\midrule
VersoGS & 17 & 3 & 11.40 & \phantom{0}0 & 0.5 \\
\bottomrule
\end{tabular}
\end{table}

\Cref{tab:supp_abl_inst_test} gives the instance propagation on the test set.
In 26 of the 34 propagation edits and in all 15 control edits, one copy changes in the edited view.
In these propagation edits the other copies are hidden, and in the control edits another copy is visible and unchanged, so the changed pixels do not separate the two cases.
The \emph{w/o intent head} variant extends all 49 edits and changes 9.4\% of the background of the control edits, against 0.5\% for VersoGS, and its hidden error is the lowest because it extends every edit.
The \emph{intent w/o unchanged share} variant retrains the intent head without the unchanged share $r$ and without the similarity term to the unchanged set $\mathcal{U}$, so the head still reads the statistics $\mathbf{d}$.
It extends 2 of the 26 propagation edits with one changed copy, where VersoGS extends 17, and one control edit, and its hidden error rises to 15.66, against 16.92 without the instance propagation.
When several copies change in the edited view, the changed region itself shows that the edit repeats, and this head extends 6 of the 8 such edits.
VersoGS extends 3 of them.

\subsection{Other Design Choices}
\label{sec:supp_abl_other}

\noindent{\textbf{Seed Readout, Camera Coordinates and FiLM.}}
The \emph{w/o seed readout}, \emph{w/o camera coordinates} and \emph{w/o FiLM} variants are each trained twice with the random seeds of the two full-model runs.
The \emph{w/o seed readout} variant removes the separate attention to positive and negative seeds, increasing visible error in both runs while hidden error stays within the variation of the full model.
The \emph{w/o camera coordinates} variant omits the camera-coordinate geometry features, and \emph{w/o FiLM} removes feature modulation by the edit vector.
Their effects on hidden error reverse across runs.

\noindent{\textbf{Gate Statistics.}}
The \emph{gate statistics of the local head} variant computes the gate statistics from auxiliary predictions instead of observed pixel changes and produces identical results, so these predictions are not needed at inference.

\noindent{\textbf{Synthetic Edits.}}
The \emph{w/o synthetic edits} variant trains the color stage on Blender edits alone, increasing both visible and hidden errors.
Less of the background changes, because its edits spread less.

\noindent{\textbf{Gate and Blender Edits.}}
The \emph{w/o gate and Blender edits} variant trains without the gate on synthetic edits alone.
Its changed background is close to that of \emph{w/o gate}, with higher visible and hidden errors.

\noindent{\textbf{Local Color Map in Training.}}
The \emph{local color map in training} variant fits the map during training with comparable accuracy, so training uses kernel averaging and inference uses the map (\cref{sec:supp_train}).

\subsection{Edits Beyond One Object}
\label{sec:supp_abl_groups}

This section compares VersoGS with the \emph{changed pixels only} variant of \cref{sec:supp_abl_boundary} on edits that are not one object.
The edits are built on scenes that no model was trained on, in the same way as the repeated-object edits (\cref{sec:supp_bench}).
An affine change of the view-independent color is applied to a set of Gaussians, and the edited view and the ground truth are renderings of the edited 3DGS scene, so the ground truth is exact.

\begin{table*}[t]
\centering
\caption{Edits beyond one object, with the two training runs of VersoGS and of the \emph{changed pixels only} variant (run 1 / run 2).
The groups of objects are split by the share of the edited view that the edit changes.
Changed bg.\ is the changed background and Transfer the edit transfer.}
\label{tab:supp_groups}
\small
\setlength{\tabcolsep}{6pt}
\begin{tabular}{lccccc}
\toprule
 & & \multicolumn{2}{c}{Changed bg.\,(\%)$\downarrow$} & \multicolumn{2}{c}{Transfer\,(\%)$\uparrow$} \\
\cmidrule(lr){3-4}\cmidrule(lr){5-6}
 & Edits & VersoGS & Variant & VersoGS & Variant \\
\midrule
\multicolumn{6}{l}{\textit{Groups of objects}} \\
\quad below 25\% of the view & \phantom{0}41 & 0.38 / 0.25 & 0.62 / 0.52 & 72.5 / 68.0 & 71.9 / 70.9 \\
\quad 25 to 50\% & \phantom{0}81 & 0.69 / 1.00 & 2.41 / 2.70 & 42.7 / 41.0 & 48.8 / 47.6 \\
\quad 50 to 75\% & \phantom{0}46 & 1.72 / 3.43 & 4.73 / 6.78 & 31.5 / 32.4 & 38.3 / 37.3 \\
\quad 75\% and above & \phantom{0}72 & 2.86 / 5.21 & 5.57 / 7.24 & 36.7 / 35.0 & 44.1 / 42.7 \\
\quad all & 240 & 1.49 / 2.60 & 3.50 / 4.47 & 43.8 / 42.2 & 49.3 / 48.1 \\
\midrule
\textit{Edits of one hue} & \phantom{0}58 & 1.51 / 1.59 & 4.08 / 4.68 & 29.7 / 28.9 & 28.6 / 29.4 \\
\bottomrule
\end{tabular}
\end{table*}

\noindent{\textbf{Groups of Objects.}}
A group starts from one object of a view and adds the objects nearest to it until the edit covers a target share of the view, from 10\% to 90\% in steps of 10 points.
Every Gaussian of the group receives the tint of \cref{sec:supp_bench} or is darkened by $\mathbf{c}_i\leftarrow0.5\,\mathbf{c}_i$.
On the nine test scenes and the three validation scenes, this gives 240 edits, 157 tints and 83 darkenings, of 2 to 47 objects each, scored on 24 or 48 novel views.

\noindent{\textbf{Edits of One Hue.}}
For each of up to three dominant hues of a scene, every Gaussian whose hue lies within 20 degrees of it receives a hue rotation by 120 degrees in one edit and a tint in another, and one more edit rotates the hue of every saturated Gaussian of the scene.
Such an edit recolors surfaces all over the scene, as the large human edits of IReNe do.
On the nine test scenes, this gives 29 edits, each from two edited views and 58 in total, which change 23\% to 100\% of the edited view.

\noindent{\textbf{Edit Transfer.}}
The edit transfer is the share of the color difference between the unedited scene and the ground truth that an edit removes, $1-\Delta E_{\mathrm{edit}}/\Delta E_{\mathrm{none}}$, where both errors are measured inside the edited region of the novel views, for the edited and for the unedited scene.
Two models are compared at equal transfer when they carry the same share of the edit to the novel views.

\noindent{\textbf{Results.}}
\Cref{tab:supp_groups} gives the changed background and the edit transfer of both models.
On the groups of objects, the variant changes more of the background in every range of the edited share and in both pairs of runs, 3.50\% and 4.47\% over all groups against 1.49\% and 2.60\%.
Below a quarter of the view, both models stay under 1\%.
From a quarter on, the variant changes 4.69\% of the background against 2.40\%, and it transfers 44.1\% of the edit against 37.4\%.
On the edits of one hue, the two models transfer the same share of the edit, 29.3\% and 29.0\%, and the variant changes 4.38\% of the background against 1.55\%.
This holds from both edited views, for the hue rotations and the tints, and for single hues and whole scenes.

\end{document}